%% file: arxiv_latex.tex
\documentclass[11pt]{article}

\usepackage[preprint]{acl}

\input{math_commands.tex}

\usepackage{times}
\usepackage{latexsym}
\usepackage[T1]{fontenc}
\usepackage[utf8]{inputenc}
\usepackage{microtype}
\usepackage{inconsolata}
\usepackage{graphicx}
\usepackage{url}
\usepackage{booktabs}
\usepackage{adjustbox}
\usepackage{makecell}
\usepackage{placeins}
\usepackage{needspace}
\usepackage{enumitem}

\newcommand{\thdr}[1]{\shortstack{#1}}

\title{AgentBlackBox: Learning Counterfactual World Models for Debugging and Repairing Language Agents}

\author{
  Guoshenghui Zhao\textsuperscript{1} \quad
  Jinting Liu\textsuperscript{1} \quad
  Tan Yu\textsuperscript{2} \quad
  Weijie Zhao\textsuperscript{1} \\
  \textsuperscript{1}Rochester Institute of Technology \qquad
  \textsuperscript{2}NVIDIA Corporation \\
  \texttt{gz1626@rit.edu} \quad
  \texttt{jl3080@rit.edu} \quad
  \texttt{tayu@nvidia.com} \quad
  \texttt{wjz@cs.rit.edu}
}

\begin{document}

\maketitle

\begin{abstract}
Language agents often fail when intermediate errors derail execution. We introduce AgentBlackBox, which converts failed executions into replay-verified counterfactual supervision. It diagnoses failures, proposes executable repairs, and evaluates them through verified replay from appropriate restart conditions. These branches train a Counterfactual Agent World Model (CAWM) to predict outcomes and post-repair trajectories. Its primary ranking score is read before trajectory decoding. On 2WikiMultiHopQA, DBBench, and OSBench, CAWM achieves threshold-grouped average precision of .73298/.57350/.55484 and mixed-group Top-1 accuracies of .923/.796/.873. With one repair trial, CAWM recovers 84.3--92.4\% of failures with a successful candidate. Across all retained failures, the corresponding rates are 15.49\%, 12.16\%, and 12.92\%. At the same budget on 2WikiMultiHopQA, CAWM recovers 32 more failures than always applying the final-answer check.
\end{abstract}

\section{Introduction}

Language agents increasingly solve tasks through multi-step interactions involving retrieval \citep{lewis2020rag,karpukhin2020dpr,izacard2021fid}, tool use \citep{schick2023toolformer,karpas2022mrkl,qin2024toolllm,li2023apibank,patil2024gorilla}, environment feedback, and reasoning \citep{yao2023react,lu2023chameleon,wang2024voyager,yao2022webshop,shridhar2021alfworld,nakano2021webgpt}. When such agents fail, the final error is often the consequence of an earlier mistake in retrieval, tool use, verification, or planning. Several repairs may appear plausible, but it is usually unclear which one will actually recover the task without executing it. We focus on language-model agents whose tasks, interaction traces, diagnoses, and repair proposals are represented in natural language or structured text.

Existing approaches can diagnose failures and revise outputs \citep{chen2024selfdebug,weng2023selfverification}, score candidate solutions with verifiers or reward models \citep{cobbe2021verifiers,uesato2022process,lightman2024verify}, or predict future behavior with world models \citep{sutton1991dyna,ha2018worldmodels,hafner2019planet,hafner2020dreamer,schrittwieser2020muzero,janner2019mbpo}. However, these approaches do not directly provide supervision about the consequences of alternative repairs to the same observed failure. We instead ask a counterfactual question: \emph{what would happen if each plausible repair were applied from an appropriate verified restart condition?} \citep{pearl2009causality,bottou2013counterfactual,oberst2019counterfactual,buesing2019woulda} Executing these alternatives yields supervision about both repair success and the resulting agent--environment trajectory.

\begin{figure*}[t]
\centering
\includegraphics[width=\textwidth]{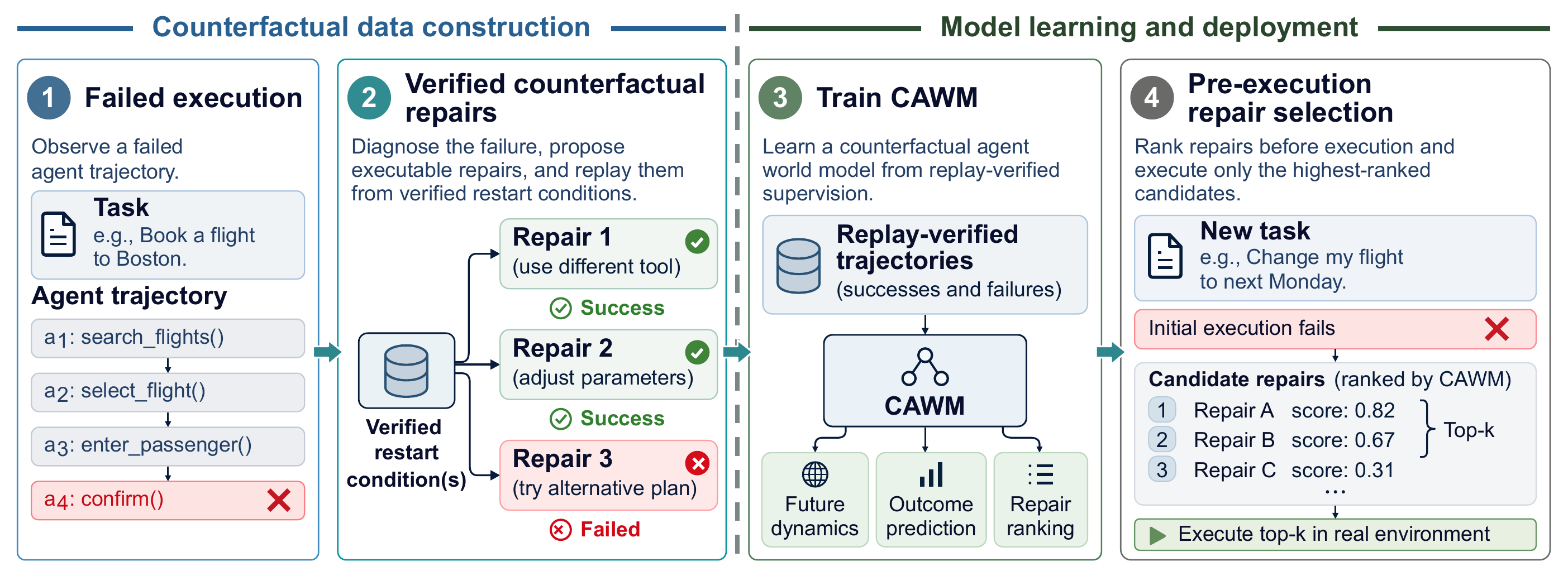}
\caption{AgentBlackBox overview. Verified repairs supply future/outcome targets for CAWM; deployment ranks repairs before selective execution. Boundaries are shared within AgentBench failures and can be operator-specific in 2WikiMultiHopQA. Replay futures/outcomes are supervision only. Tasks, outcomes, and scores are schematic.}
\label{fig:agentblackbox_overview}
\end{figure*}

Figure~\ref{fig:agentblackbox_overview} shows how AgentBlackBox uses verified repair branches to train a \emph{Counterfactual Agent World Model (CAWM)}. At test time, CAWM computes its primary repair score before trajectory decoding, and the agent executes the highest-ranked candidates within its budget.

We evaluate AgentBlackBox on 2WikiMultiHopQA \citep{ho2020twowiki} and AgentBench DBBench and OSBench \citep{liu2024agentbench}. On 2WikiMultiHopQA, CAWM recovers 465 of 503 repairable failures on its first choice, compared with 448 for the Direct ranker and 433 for a fixed final-answer check. The 32 additional recoveries over the fixed rule amount to 1.07 percentage points across all 3,001 retained failures. On the original DBBench and OSBench test sets, the gains over Direct are two groups and one group, respectively (98/117 versus 95/117 mixed groups in total).

\noindent \textbf{Contributions.} Our contributions are threefold:
\begin{itemize}[leftmargin=*]
\setlength{\itemsep}{0pt}
\setlength{\parskip}{0pt}
\setlength{\parsep}{0pt}
\setlength{\topsep}{0pt}
\vspace{-.1in}
\item We introduce \emph{AgentBlackBox}, which converts failed executions into replay-verified counterfactual supervision for agent repair.
\item We develop \emph{CAWM}, which jointly models post-repair futures, terminal outcomes, and within-failure repair ranking.
\item We quantify repair selection against fixed and learned policies at matched trial budgets, reporting recovery both on failures with a successful candidate and on all retained failures.
\end{itemize}

\section{Related Work}

\paragraph{Failure diagnosis and self-correction.} 
Self-Refine, Reflexion, CRITIC, and related methods use model- or tool-generated feedback to revise outputs and improve subsequent attempts \citep{madaan2023selfrefine,shinn2023reflexion,gou2024critic,re-rest2024,zhao2024expel,zhou2024lats}. AgentBlackBox instead compares multiple structured repairs to the same observed failure through verified replay, turning their execution-grounded consequences into supervision rather than relying only on feedback for another attempt.

\paragraph{World models for language agents.}
Language-agent world models anticipate action consequences for planning and action selection \citep{hao2023rap,yao2023tree}. WMA, WebDreamer, WebWorld, and discriminative world models learn or use predicted transitions and alternative futures to guide decisions \citep{chae2025worldmodels,gu2025webdreamer,xiao2026webworld,li2026discriminativewm}. Our setting starts from an observed failure, applies explicit repair interventions, verifies their consequences through replay, and jointly learns post-repair futures, terminal outcomes, and within-failure repair rankings.

\paragraph{Repair evaluation and counterfactual supervision.}
Reward models and verifiers score candidate outputs or intermediate decisions \citep{lambert2025rewardbench,yuan2024selfrewarding,christiano2017preferences,ouyang2022instructgpt,bai2022constitutional,deng2025agentpro,jia2025process}. AgentPRM and AgentRM extend this idea to multi-turn agents \citep{xi2025agentprm,xia2025agentrm}. Math-Shepherd \citep{wang2024mathshepherd} derives step-level supervision from sampled mathematical continuations and final-answer correctness. AgentBlackBox executes alternative repairs to an observed failure from verified restart conditions. Each branch supplies both a terminal success label and the subsequent tool interactions and observations as an auxiliary training target.

\section{AgentBlackBox}

Figure~\ref{fig:agentblackbox_overview} shows how verified repair replays (stages 1--2) supply training data for CAWM and budgeted repair selection (stages 3--4).

\subsection{Problem Formulation}

Let $i$ index a failed agent execution associated with task $q_i$. Multiple failed executions may originate from the same underlying task. We denote the observed failed trajectory as
\[
\tau_i^{\mathrm{fail}} = (o_{i,0}, a_{i,0}, o_{i,1}, \ldots, a_{i,T_i-1}, o_{i,T_i}),
\]
where $T_i$ is the number of actions, $o_{i,t}$ the observation available at step $t$, and $a_{i,t}$ the corresponding action.

For each failed execution, AgentBlackBox produces a structured diagnosis $d_i$ and a set of executable candidate repairs $\mathcal{R}_i=\{r_{i1},r_{i2},\ldots,r_{iK_i}\}$, where $K_i$ is the number of candidates and $k\in\{1,\ldots,K_i\}$ indexes a candidate. Each repair is associated with a verified restart boundary. Let $h_{ik}$ denote the retained trajectory prefix immediately before candidate $r_{ik}$ is applied, and let $\sigma_{ik}$ denote the environment state reached by replaying the prefix. In AgentBench, candidates from the same failure share the diagnosis-localized restart boundary, so $h_{ik}$ and $\sigma_{ik}$ are identical across $k$. In 2WikiMultiHopQA, repair operators may restart from different verified points, so the boundary can be candidate dependent.

Replaying $r_{ik}$ from $\sigma_{ik}$ produces a post-intervention trajectory $\tau_{ik}^{\mathrm{post}}$ and terminal outcome $y_{ik}\in\{0,1\}$, where $y_{ik}=1$ indicates successful task recovery. These candidates and replayed consequences form a counterfactual repair group.

CAWM learns $(q_i,h_{ik},d_i,r_{ik})\rightarrow(\tau_{ik}^{\mathrm{post}},y_{ik})$. The diagnosis may summarize events after the restart boundary in the original failed execution. The counterfactual trajectory and outcome serve only as training targets.

\subsection{Failure Analysis and Repair Proposal}

Given the task and complete failed trace, Qwen3.5-27B proposes a failure location, assigns an environment-specific category, and records the suspected cause, such as missing evidence or invalid tool arguments. On 2WikiMultiHopQA, five repair families are instantiated deterministically from the retrieval trace. On AgentBench, the same 27B model proposes failure-specific interventions under constrained repair schemas.

Each proposal specifies an intervention and its restart point. We validate each repair against its operator and any applicable tool schema, then remove inapplicable and duplicate AgentBench interventions. Appendices~\ref{app:production_prompts} and~\ref{app:corpus_qc} give the prompts, candidate cap and quotas.

\subsection{Verified Counterfactual Replay}

\begin{figure*}[t]
\centering
\includegraphics[width=\textwidth]{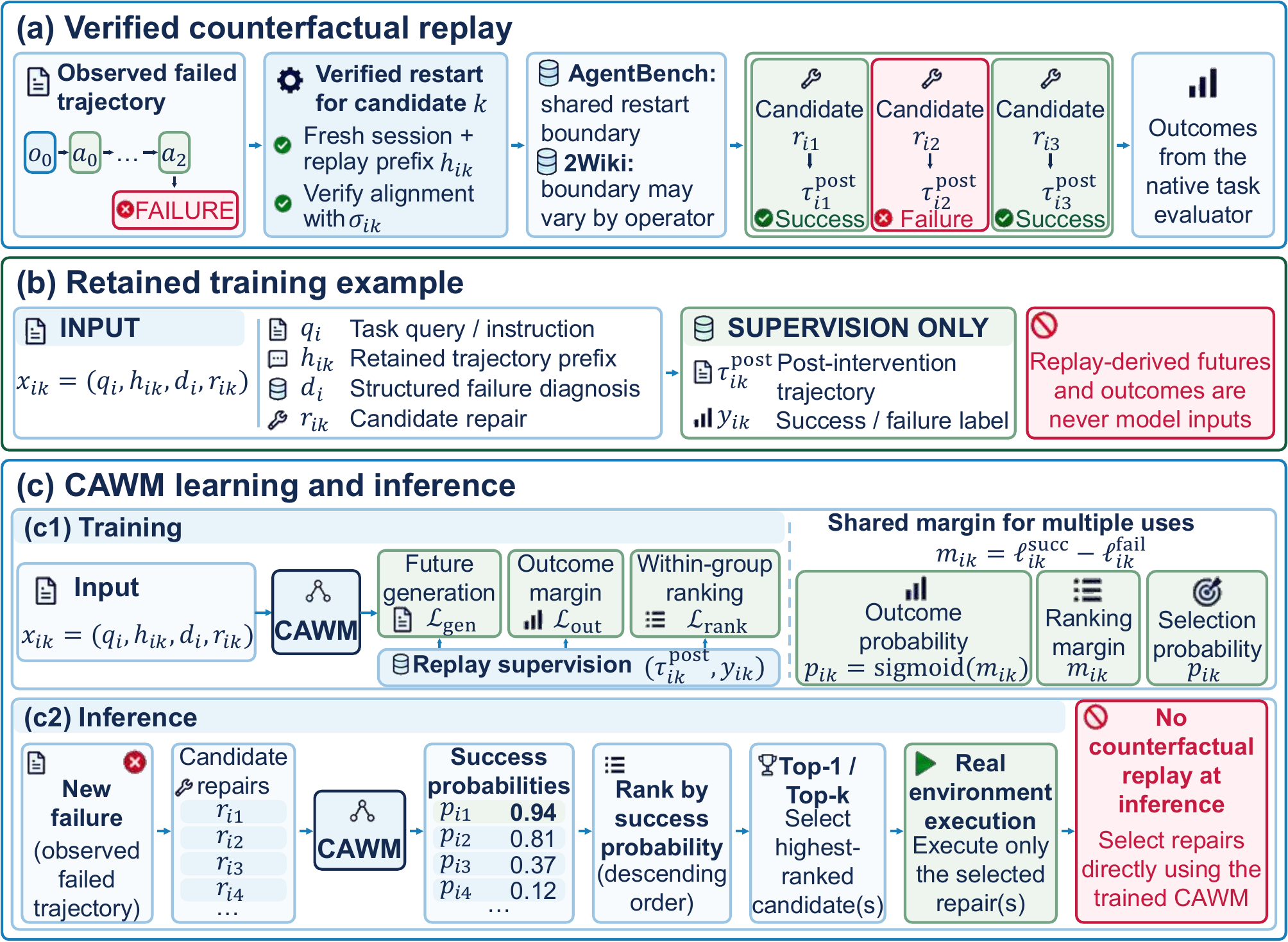}
\caption{Replay-verified supervision and CAWM training/inference. (a) Verified replay restores the candidate-specific restart condition, executes alternative repairs, and records post-intervention trajectories and native outcomes; AgentBench candidates share a restart boundary, whereas 2WikiMultiHopQA may use operator-specific boundaries. (b) The retained input is $x_{ik}=(q_i,h_{ik},d_i,r_{ik})$, while replay-derived futures and outcomes are supervision only. (c1) CAWM jointly learns future generation, direct outcome prediction, and within-group ranking; the shared margin $m_{ik}$ supports outcome prediction and ranking, with $p_{ik}=\operatorname{sigmoid}(m_{ik})$ used for selection. (c2) At inference, candidates are ranked by $p_{ik}$ before Top-1/Top-$k$ execution, with no counterfactual replay. Scores are illustrative.}
\label{fig:replay_cawm}
\end{figure*}

For each candidate, AgentBlackBox opens a fresh session, replays $h_{ik}$ and verifies the restored state $\sigma_{ik}$ before applying $r_{ik}$ (Figure~\ref{fig:replay_cawm}(a)). The agent resumes until termination or the execution limit. We record $\tau_{ik}^{\mathrm{post}}$ and the native evaluator's outcome $y_{ik}$, conditional on the restart state and continuation settings.

Verification is environment dependent. For 2WikiMultiHopQA, replay uses the frozen corpus/retriever configuration with prefix identity checks. For DBBench, fresh sessions replay the original prefix while checking task identity, tool schema, and canonicalized observations. For OSBench, replay additionally uses the environment-seed contract and requires agreement of the non-empty replayed prefix after canonicalization. Canonicalization removes transport-specific identifiers and normalizes representation-level differences without discarding task-relevant content.

We exclude branches whose provenance or restored state cannot be verified. A valid intervention that runs but fails the native task check remains a negative example ($y_{ik}=0$).

\subsection{Replay-Verified Counterfactual Supervision}

For each failed execution, the retained branches form $\mathcal{G}_i=\{(x_{ik},\tau_{ik}^{\mathrm{post}},y_{ik})\}_{k=1}^{K_i}$, with $x_{ik}=(q_i,h_{ik},d_i,r_{ik})$ (Figure~\ref{fig:replay_cawm}(b)). Candidates share the diagnosis $d_i$. A \emph{mixed repair group} contains both successful and unsuccessful candidates and supplies within-failure ranking pairs. All-success and all-failure groups train only the trajectory and outcome objectives.

\subsection{Counterfactual Agent World Model}

Figure~\ref{fig:replay_cawm}(c1) summarizes CAWM training using the replay-verified example in Figure~\ref{fig:replay_cawm}(b). Given the pre-execution input $x_{ik}$, CAWM jointly learns post-repair dynamics, direct terminal-outcome prediction, and within-failure repair ranking, with a shared margin for outcome prediction and ranking.

For generative world modeling, let $z_{ik}$ denote the serialized replay target for candidate $r_{ik}$. In the full CAWM objective, the canonical terminal-outcome record is serialized before the replay-observed post-intervention trajectory $\tau_{ik}^{\mathrm{post}}$. Let $\theta$ denote the parameters of CAWM. The generative objective is $\mathcal{L}_{\mathrm{gen}}^{(ik)}=-\log p_{\theta}(z_{ik}\mid x_{ik})$, implemented as the model's mean loss over supervised target tokens, with prompt tokens masked from the language-modeling loss. The outcome-first serialization ensures that the canonical success/failure decision occurs before the future-trajectory tokens.

To obtain a scalar repair-success signal, we score the canonical outcome alternatives directly from the pre-execution input and their shared outcome prefix; the generated future trajectory is not fed back into a second evaluator. Let $\ell_{ik}^{\mathrm{succ}}$ and $\ell_{ik}^{\mathrm{fail}}$ denote the logits assigned to the success and failure alternatives at their first tokenizer-level point of distinction. We define $m_{ik}=\ell_{ik}^{\mathrm{succ}}-\ell_{ik}^{\mathrm{fail}}$ and $p_{ik}=\operatorname{sigmoid}(m_{ik})$. The verified replay outcome $y_{ik}$ directly supervises this margin through $\mathcal{L}_{\mathrm{out}}^{(ik)}=-y_{ik}\log p_{ik}-(1-y_{ik})\log(1-p_{ik})$.

Outcome prediction alone does not explicitly require a successful repair to score above unsuccessful alternatives for the same failure. We therefore add within-group ranking supervision for mixed repair groups. For group $\mathcal{G}_i$, let $\mathcal{P}_i=\{(k^{+},k^{-}):y_{ik^{+}}=1,\;y_{ik^{-}}=0\}$ denote all successful--unsuccessful candidate pairs. The pairwise ranking loss is
\[
\begin{aligned}
\mathcal{L}_{\mathrm{rank}}^{(i)}
&=
\frac{1}{|\mathcal{P}_i|}
\sum_{(k^{+},k^{-})\in\mathcal{P}_i}
\\[-2pt]
&\quad
\log\!\bigl(1+\exp[-(m_{ik^{+}}-m_{ik^{-}})]\bigr).
\end{aligned}
\]
following the standard pairwise logistic ranking form \citep{burges2005ranknet}. All successful--unsuccessful pairs in a mixed group are used and averaged within the group so groups with more pairs are not overweighted.

The complete CAWM objective is
\[
\begin{aligned}
\mathcal{L}
&=
\mathbb{E}_{(i,k)}
\left[
\mathcal{L}_{\mathrm{gen}}^{(ik)}
+
\lambda_{\mathrm{out}}
\mathcal{L}_{\mathrm{out}}^{(ik)}
\right]
\\[-2pt]
&\quad+
\mu_{\mathrm{rank}}
\mathbb{E}_{i\in\mathcal{M}}
\left[
\mathcal{L}_{\mathrm{rank}}^{(i)}
\right].
\end{aligned}
\]
where $\mathcal{M}$ is the set of mixed repair groups and $\lambda_{\mathrm{out}}$ and $\mu_{\mathrm{rank}}$ control the auxiliary direct-outcome and ranking terms. Future modeling, direct outcome prediction, and within-group ranking provide complementary supervision while sharing the same outcome margin as the primary candidate score.

\subsection{Inference-Time Repair Selection}

Figure~\ref{fig:replay_cawm}(c2) summarizes inference after the failure-diagnosis and repair-proposal stages. For each candidate repair $r_{ik}$, the framework forms $x_{ik}=(q_i,h_{ik},d_i,r_{ik})$ without executing the candidate in the environment. Before decoding any future-trajectory tokens, CAWM scores the success/failure decision and computes $p_{ik}=\operatorname{sigmoid}(m_{ik})$. Candidates are ranked primarily by $p_{ik}$; because it is monotonic in $m_{ik}$, the ordering is equivalent when scores are distinct. Exact ties use predicted reward, original rank and a stable candidate identifier. For Top-1 only, we can decode the reward just for candidates tied at the highest unrounded primary score (Appendix~\ref{app:screening_paths}).

The agent then executes only the highest-ranked repair under a Top-1 policy or up to the top-$k$ available candidates under a fixed budgeted Top-$k$ policy. Candidate trials are independent: each selected repair is evaluated from its own verified pre-intervention state rather than being applied on top of a previous repair attempt. The fixed-budget analysis in Figure~\ref{fig:recovery_execution_tradeoff} counts all $\min(k,K_i)$ trials. The early-stopping analysis in Appendix~\ref{app:execution_budgets} counts trials through the first evaluator-confirmed success or the cap. Counterfactual replay supplies training supervision offline; inference-time scoring does not require observing any candidate's replay-derived future or outcome.

\section{Experimental Setup}

\paragraph{Evaluation environments.}
We evaluate AgentBlackBox on 2WikiMultiHopQA \citep{ho2020twowiki} and AgentBench DBBench and OSBench \citep{liu2024agentbench}, covering retrieval, database interaction, and operating-system tool use. These environments expose complementary failures in evidence acquisition, tool selection and arguments, execution order, and downstream planning. Native task evaluators determine terminal repair outcome $y_{ik}$. On 2WikiMultiHopQA the evaluator uses the gold answer both to identify the original failure and to verify each attempted repair. CAWM ranks candidates from the observed failure and candidate input. Early stopping assumes access to the evaluator after each attempt.

\paragraph{Replay-verified counterfactual corpora.}

\begin{table}[t]
\centering
\small
\setlength{\tabcolsep}{1.7pt}
\caption{Replay-verified corpus summary. Branch counts are train/dev/test; repairable and mixed counts refer to held-out test groups. 2Wiki denotes 2WikiMultiHopQA.}
\label{tab:corpus_stats}
\begin{tabular}{@{}lrrr@{}}
\toprule
Environment & \thdr{Verified branches\\train/dev/test} & \thdr{Test\\repairable} & \thdr{Test\\mixed} \\
\midrule
2Wiki & 69,995/15,000/15,005 & 503 & 494 \\
DBBench & 7,023/1,539/1,438 & 70 & 54 \\
OSBench & 7,073/1,460/1,467 & 74 & 63 \\
\bottomrule
\end{tabular}
\end{table}

We construct train, development, and held-out test corpora with the pipeline in Section~3, splitting at the native benchmark-instance level to prevent leakage. Table~\ref{tab:corpus_stats} summarizes corpus scale and held-out repair-group composition. A group is \emph{repairable} if any candidate succeeds and \emph{mixed} if it contains both successful and unsuccessful candidates. Full corpus details are in Appendix~\ref{app:corpus_qc}.

\paragraph{Models and training protocol.}
CAWM uses Qwen/WebWorld-32B with two LoRA adapters \citep{hu2022lora}, one for 2WikiMultiHopQA and one for joint DBBench/OSBench. Qwen/Qwen3.5-9B performs the initial execution and repair continuation, with default decoding temperatures of 0 on 2Wiki and 0.2 on AgentBench. Qwen/Qwen3.5-27B diagnoses failures and instantiates AgentBench repairs. The five 2Wiki repair families are instantiated deterministically. We set $\lambda_{\mathrm{out}}=\mu_{\mathrm{rank}}=1$ and use end-of-training adapters. The main comparisons use seed 42. The future-supervision ablations also use seeds 17 and 29. Appendix~\ref{app:training_compute} gives training, decoding and compute settings.

\paragraph{Baselines and ablations.}

\begin{table}[t]
\centering\small
\caption{Candidate success discrimination on the held-out pools. AUROC gives ties half credit. AP in the lower panel groups all equal scores at one threshold. Appendix~\ref{app:outcome_results} gives the fixed-order AP comparison for the learned models.}
\label{tab:outcome_prediction}
\begin{adjustbox}{max width=\linewidth}
\begin{tabular}{@{}lrrr@{}}
\toprule
Method & 2Wiki & DBBench & OSBench \\
\midrule
\multicolumn{4}{@{}l}{\emph{AUROC}}\\
Repair-type prior & -- & .616 & .573 \\
XGBoost & .747 & .700 & .694 \\
LLM-as-a-Judge & .856 & .769 & .742 \\
WMA-style WM & .873 & .774 & .746 \\
AgentRM-style RM & .922 & .811 & .777 \\
Outcome-only SFT & \underline{.943} & \underline{.832} & \underline{.818} \\
\textbf{CAWM} & \textbf{.964} & \textbf{.855} & \textbf{.828} \\
\midrule
\multicolumn{4}{@{}l}{\emph{Threshold-grouped AP}}\\
Repair-type prior & -- & .09988 & .08453 \\
CAWM & .73298 & .57350 & .55484 \\
\bottomrule
\end{tabular}
\end{adjustbox}
\end{table}

Baselines span repair-type priors, XGBoost \citep{chen2016xgboost}, an unfine-tuned LLM-as-a-Judge, WMA-style future modeling, AgentRM-style reward modeling, Outcome-only SFT, and a Direct repair ranker. We also evaluate a fixed final-answer check on 2Wiki and the first retained repair in the 27B proposer\textquotesingle{}s original AgentBench order. We include random and oracle orderings. Future-only SFT isolates trajectory modeling. The comparison methods use only pre-execution information at test time. We additionally ablate future generation, direct outcome supervision, within-group ranking, the explicit diagnosis, and retained failure context. Baseline and ablation details are in Appendices~\ref{app:method_details} and~\ref{app:objective_context_ablation}.

\paragraph{Code and data availability.}
The anonymous Software supplement contains the prompt builders and metric-export scripts.\footnote{Anonymous code repository: \url{https://anonymous.4open.science/r/agentblackbox-paper-133F/}} The anonymous Data supplement gives benchmark counts, aggregate paired outcomes, early-stopping statistics, timing results and inputs for the prompt builders. Appendix~\ref{app:production_prompts} gives the templates and access details.

\paragraph{Evaluation metrics.}

\begin{table}[t]
\centering
\small
\caption{One-trial repair selection. The upper panel reports mixed-group Top-1/MRR. The lower panel includes the first retained candidate in the AgentBench 27B proposal order. The lower panel counts recoveries over all retained failures. Underlining marks the strongest comparison score.}
\label{tab:repair_selection}
\begin{adjustbox}{max width=\linewidth}
\begin{tabular}{@{}lrrr@{}}
\toprule
Method & 2Wiki & DBBench & OSBench \\
\midrule
Final-answer check & .858\,/\,-- & -- & -- \\
WMA-style WM & .781\,/\,.880 & .685\,/\,.826 & .746\,/\,.856 \\
AgentRM-style RM & .834\,/\,.905 & .685\,/\,.811 & .810\,/\,.882 \\
Outcome-only SFT & .877\,/\,.938 &
\underline{.759}\,/\, .852 &
.841\,/\,.896 \\
Direct repair ranker & \underline{.889}\,/\,\underline{.942} & \underline{.759}\,/\,\underline{.861} & \underline{.857}\,/\,\underline{.902} \\
\textbf{CAWM} & \textbf{.923}\,/\,\textbf{.957} & \textbf{.796}\,/\,\textbf{.883} & \textbf{.873}\,/\,\textbf{.918} \\
\midrule
\multicolumn{4}{@{}l}{\emph{Recovered / all retained failures}}\\
Final-answer check & 433/3,001 & -- & -- \\
27B proposer-first & -- & 55/485 & 63/511 \\
Outcome-only SFT & 442/3,001 & 57/485 & 64/511 \\
Direct repair ranker & 448/3,001 & 57/485 & 65/511 \\
\textbf{CAWM} & \textbf{465/3,001} & \textbf{59/485} & \textbf{66/511} \\
\bottomrule
\end{tabular}
\end{adjustbox}
\end{table}

We evaluate four automatic dimensions. \emph{Outcome prediction} uses AUROC and average precision (AP) as primary discrimination metrics \citep{fawcett2006roc,davis2006pr}, with thresholded and calibration metrics reported in Appendix~\ref{app:outcome_results}. \emph{Trajectory fidelity} measures first-action, action-kind, next-observation, tool-sequence, and trajectory-edit agreement; eligibility rules and additional diagnostics are in Appendix~\ref{app:dynamics_results}. \emph{Repair selection} is evaluated primarily on mixed groups using Top-1, MRR \citep{voorhees1999trec}, NDCG \citep{jarvelin2002ndcg}, and Recovery@$k$, the fraction of repairable groups with a successful repair in the top $k$. We also report recovery over all retained failure groups, including those with no successful candidate. Figure~\ref{fig:recovery_execution_tradeoff} compares fixed budgets on repairable groups, counting $\min(k,K_i)$ trials without early stopping. Appendix~\ref{app:followup_budget} separates candidate coverage from selection quality. Appendix~\ref{app:screening_paths} reports end-to-end elapsed time. For principal CAWM metrics, we additionally report 95\% confidence intervals from 1,000 percentile bootstrap resamples (seed 42) at the native benchmark-instance level, resampling all derived failures, repair groups, and branches together within each sampled instance; results are in Appendix~\ref{app:bootstrap_ci}. Human evaluation is described in the Analysis section and Appendix~\ref{app:human_evaluation}.

\section{Main Results}

\paragraph{Terminal outcome prediction.}

CAWM has the highest AUROC in all three environments (Table~\ref{tab:outcome_prediction}). Compared with the strongest learned baseline, Outcome-only SFT, its gains are .021, .023 and .010. Using the same fixed-order AP convention for both learned models, the gains are .120, .078 and .130. Grouping equal scores at a common threshold changes CAWM's AP by at most .00078 (Appendix~\ref{app:outcome_results}).

\paragraph{Repair selection.}
On the 494 mixed 2Wiki groups, CAWM's first choice succeeds in 456, Direct's in 439, and the fixed final-answer check in 424 (Table~\ref{tab:repair_selection}). Adding nine all-success groups gives 465/503 for CAWM and 433/503 for the fixed rule. CAWM's gain over the rule is 6.48 percentage points on mixed groups and 1.07 points on all 3,001 retained failures. CAWM and Direct recover 43 and 41 of 54 mixed groups on DBBench and 55 and 54 of 63 on OSBench. Across the 43 native tasks, this is a descriptive gain of three mixed groups (98/117 versus 95/117, $+2.56$ percentage points). On the final AgentBench candidate pools, the first eligible 27B proposal recovers 118/996 retained failures and CAWM recovers 125/996 ($+0.70$ points, 95\% CI $[-0.40,1.89]$). Appendices~\ref{app:bootstrap_ci} and~\ref{app:paired_proposer} give the domain results.

\paragraph{Post-repair trajectory fidelity.}

\begin{table}[t]
\centering
\small
\caption{Representative post-repair trajectory fidelity. Cells report Future-only SFT / CAWM; full metrics and baselines are in Appendix~\ref{app:dynamics_results}.}
\label{tab:dynamics}
\begin{adjustbox}{max width=\linewidth}
\begin{tabular}{@{}lrrr@{}}
\toprule
Environment & \thdr{First act.\\EM} & \thdr{Next obs.\\match} & \thdr{Tool-seq.\\sim.} \\
\midrule
2Wiki & .777/.756 & .482/.478 & .798/.773 \\
DBBench & .502/.511 & .516/.480 & .815/.805 \\
OSBench & .639/.612 & .575/.563 & .897/.883 \\
\bottomrule
\end{tabular}
\end{adjustbox}
\end{table}

Future-only SFT slightly exceeds CAWM on next-observation accuracy in all three domains (Table~\ref{tab:dynamics}). With the verified prefix and prescribed action fixed and the tool return and terminal outcome hidden, state copying, Future-only and CAWM correctly predict 810, 1,836 and 1,785 of 3,400 jointly scorable 2Wiki observations. This ordering holds for later key states and in both tool environments. CAWM predicts both states correctly in 102/220 same-prefix 2Wiki repair pairs with different verified next states (Appendix~\ref{app:conditioned_dynamics}).

\paragraph{Execution efficiency.}

\begin{figure}[t]
\centering
\includegraphics[width=\linewidth]{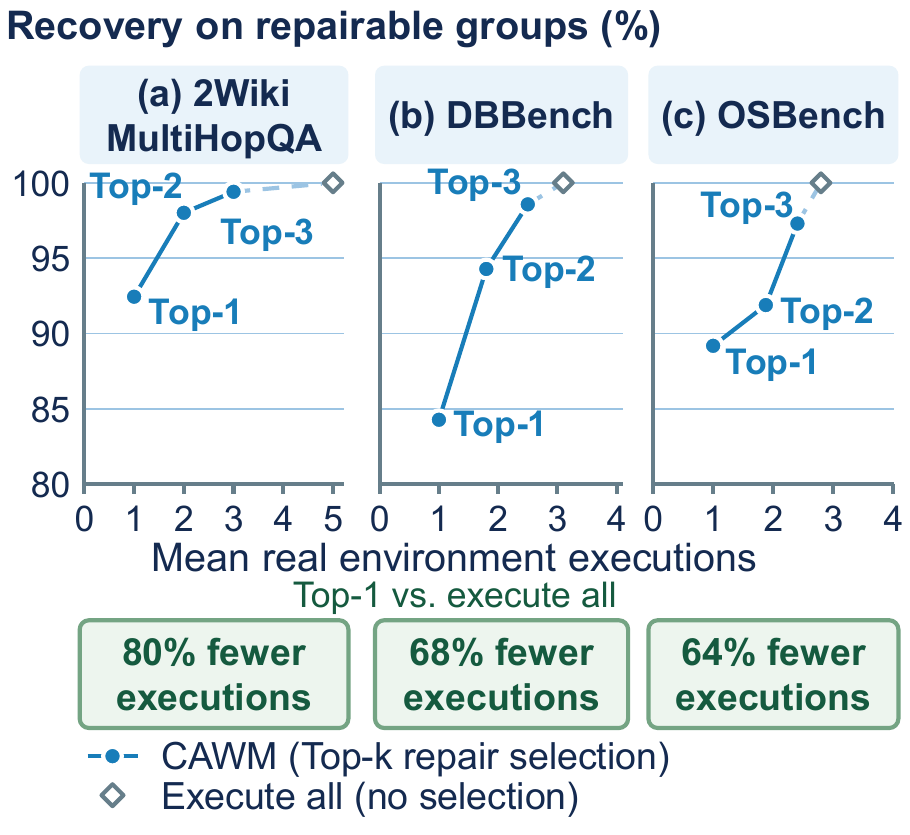}
\caption{Recovery over repairable failures. Circles show CAWM at fixed trial caps 1, 2, and 3. The diamond shows exhaustive execution. The horizontal axis counts candidate trials and the callouts give the one-trial reduction relative to exhaustive execution on the same pool. Table~\ref{tab:execution_efficiency} gives the coordinates.}
\label{fig:recovery_execution_tradeoff}
\end{figure}

Figure~\ref{fig:recovery_execution_tradeoff} reports recovery on repairable failures. Table~\ref{tab:repair_selection} gives one-trial counts over all retained failures. On 2Wiki, any Top-1 policy uses one of five trials, 80\% fewer than exhaustive execution. On the 3,001 retained failures, CAWM leads Direct and Outcome-only at cap one (465, 448 and 442 recoveries) but trails both at cap two (493, 495--499 and 501--503). The ranges follow from Top-1 and rounded MRR. With verified early stopping at that cap, CAWM, Direct, Outcome-only and a fixed final-answer check followed by an evidence check average 1.845, 1.851, 1.853 and 1.856 trials per retained failure (Appendices~\ref{app:execution_budgets} and~\ref{app:policy_curves}).

\paragraph{Screening cost and evaluation scope.}
On 2Wiki full screening takes 127.60 amortized model seconds per five-candidate group, including 0.92~s for outcome scoring. We also timed three Top-1 paths on the same 996 AgentBench failures, from failure handoff through native verification. Full generation, score only and generation on exact top-score ties take 490.0, 50.2 and 57.1~s per failure and recover 125, 124 and 125 failures. Generating only on top ties reproduces all 996 full-path first choices with 47 candidate generations (Appendix~\ref{app:screening_paths}).

\begin{figure*}[t]
\centering
\includegraphics[width=\textwidth]{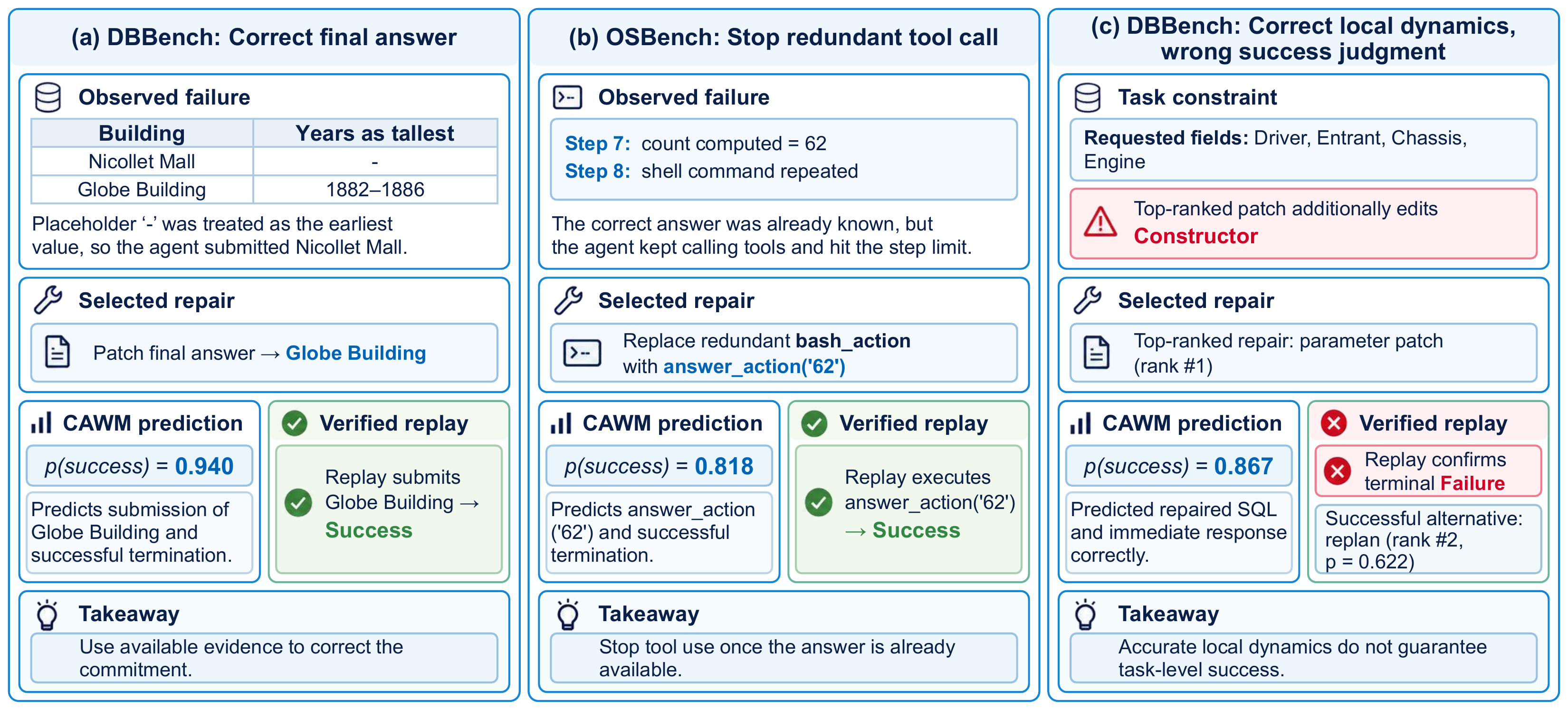}
\caption{Held-out qualitative cases. (a--b) Successful repairs with one-step futures matching verified replay. (c) A DBBench argument patch predicts the local SQL transition correctly but violates the task by changing \texttt{Constructor}; a successful replan ranks second. Displayed $p$ values are CAWM-predicted repair-success probabilities, while replay outcomes use native task evaluation. These cases illustrate model behavior rather than estimate its prevalence.}
\label{fig:qualitative_cases}
\end{figure*}

\paragraph{What does reranking add to a repair?}
Starting from the same state, we matched the diagnosis, continuation seed, executor and action budget for 100 failures per AgentBench domain, each with three seeds. Relative to diagnosis alone, the first 27B proposal adds 11 successes per 300 planned continuations in each domain. CAWM adds three further successes by reranking the same pool. This last difference is $+1.00$ percentage point in each domain, with 95\% intervals $[-0.67,2.69]$ on DBBench and $[-1.72,3.67]$ on OSBench. The full repair intervention adds 14/300 over diagnosis alone (Appendix~\ref{app:matched_continuations}).

\section{Analysis}

\paragraph{What drives CAWM performance?}

\begin{table}[t]
\centering
\small
\caption{Objective ablations. Cells report fixed-order candidate AP / mixed-group Top-1. Seed 42 uses 494, 54 and 63 mixed groups, respectively. Each group has equal weight. Appendix~\ref{app:objective_context_ablation} gives counts and context ablations.}
\label{tab:component_ablation}
\begin{adjustbox}{max width=\linewidth}
\begin{tabular}{@{}lrrr@{}}
\toprule
Method & 2Wiki & DBBench & OSBench \\
\midrule
\textbf{Full CAWM} & \textbf{.733/.923} & \textbf{.573/.796} & \textbf{.554/.873} \\
w/o future supervision & .663/.893 & .514/.778 & .464/\textbf{.873} \\
w/o direct outcome & .623/.889 & .457/.778 & .443/.825 \\
w/o ranking supervision & .707/.862 & .531/.759 & .539/.857 \\
\bottomrule
\end{tabular}
\end{adjustbox}
\end{table}

With the outcome and ranking objectives fixed, future supervision increases seed-42 candidate AP by .070/.059/.090 across 2Wiki, DBBench and OSBench. First-choice successes change from 441 to 456, 42 to 43 and 55 to 55. Over three training seeds the mean paired Top-1 gains are 2.70, 1.85 and 0.53 percentage points (Appendix~\ref{app:future_pair}). Without the ranking objective on 2Wiki, adding the future raises AP from .613 to .707 while first-choice successes fall from 433 to 426.

To separate the information in the replay from additional training tokens, we also replaced the true future with another training task's future matched on domain, repair type, outcome and supervised length. At identical future-token budgets, the true future adds 13/12/12 first-choice hits on 2Wiki across seeds 42/17/29. The corresponding changes are 1/1/1 on DBBench and 1/0/1 on OSBench. The scores used for this comparison precede future decoding (Appendix~\ref{app:followup_training}).

\paragraph{Performance across repair types and trajectory length.}

The fixed final-answer check is the strongest of the five constant policies on the 494 mixed 2Wiki questions. CAWM's 32 additional successes give an exact two-sided $p\leq .0027$ under every compatible pairing, or $p\leq .0135$ after Bonferroni correction for the five choices (Appendix~\ref{app:bootstrap_ci}). Each question offers only one candidate per type, precluding a within-question, same-type test (Appendices~\ref{app:repair_difficulty} and~\ref{app:followup_training}).

\paragraph{Qualitative cases.}
The repairs in Figure~\ref{fig:qualitative_cases}(a--b) submit the corrected answer, Globe Building, and the already-computed count of 62, respectively. In (c), CAWM predicts the SQL response correctly but overlooks an unrequested field change, scoring the rejected patch (.867) above a successful replan (.622).

\paragraph{Human evaluation.}

Two collaborators rated 200 valid, nonempty held-out predictions on four 0--2 scales, one rater per case. Outcome plausibility scored highest, with full endorsement for 89.2\% of predicted failures and 58.6\% of predicted successes (Appendix~\ref{app:human_evaluation}).

\FloatBarrier
\section{Conclusion}

AgentBlackBox learns repair selection from verified executions of alternative repairs. True replay futures improve one-trial selection most clearly on 2Wiki. CAWM leads Direct on 2Wiki with one repair trial (465 versus 448 recoveries), while Direct recovers at least 495 failures to CAWM's 493 with two trials. On AgentBench, a concrete repair helps the executor resume. The additional gain from reranking the first 27B proposal is small and uncertain. On the original pools, even perfect selection would recover only 38, 11 and eight additional failures on 2Wiki, DBBench and OSBench, respectively. Further gains beyond these counts require successful candidates for failures the current pools do not cover (Appendix~\ref{app:followup_budget}).

\section{Limitations}

AgentBlackBox requires verified counterfactual replay and a native outcome check. These requirements limit application to partially observable or irreversible environments. The main selector comparisons use seed 42, one executor, two adapters and predefined repair operators. The matched future-supervision ablation spans three training seeds. The continuation experiment covers retained AgentBench failures with a common action budget. Coverage is measured on retained failures under the original candidate generators. Generalization to unseen operator families, domains or executors requires separate evaluation. The measured latency comparison covers three 32B scoring paths on AgentBench. It does not measure the wall-clock advantage of using a 32B ranker over the 27B proposal order. The action-conditioned dynamics comparison uses branches on which both models return scorable states. Offline supervision for state-changing tools requires an isolated copy or a faithful dry run. For changing online sources, replay labels apply to captured evidence. Human evaluations use a stratified, validity-filtered sample with disjoint single ratings. They describe the plausibility of the model outputs. Each case has one rater and the study has no human-rated comparator.

\bibliography{iclr2027_conference}

\FloatBarrier
\appendix

\section{Additional Method Details}
\label{app:method_details}

This section provides implementation details omitted from the main presentation of AgentBlackBox. We describe the structured failure representation, environment-specific repair operators, replay verification, construction of replay-verified supervision, the CAWM scoring objective, and inference-time repair selection.

\subsection{Structured Failure Diagnosis and Localization}

For each failed execution, AgentBlackBox constructs a structured diagnosis from the task, the complete observed failed trajectory, and native environment feedback. The diagnosis record identifies a localized failure step, a failure family and subtype, a root-cause description, supporting trajectory evidence, and a counterfactual hypothesis describing how the failure could be corrected. Because diagnosis occurs after the original execution has failed, it may reference events that occur after the eventual repair restart boundary; these events are part of the already-observed failure and are available before any candidate repair is executed. Replay-derived success labels, rewards, evaluator outputs, and counterfactual futures are never exposed during diagnosis.

The diagnosis defines the common intervention location used by AgentBench. For 2WikiMultiHopQA, the operator can refine this into a candidate-specific restart boundary: retrieval-query and retrieval-budget repairs restart at the relevant search step, multihop decomposition can restart earlier, and answer-oriented checks restart near the final commitment. We therefore use $h_{ik}$ for the retained prefix associated with candidate $r_{ik}$ and $\sigma_{ik}$ for its restored pre-intervention state. In AgentBench, these quantities are shared across candidates from the same failure.

\subsection{Repair Operator Families}

AgentBlackBox uses environment-specific repair operator families rather than unconstrained free-form rewriting. These operators specify the type and location of an intervention, while failure-specific semantic content can be instantiated by the diagnosis and repair modules when required. Table~\ref{tab:repair_operators} summarizes the operator families used in our experiments.

\begin{table}[t]
\centering
\caption{Repair operator families used to construct executable counterfactual interventions. 2WikiMultiHopQA uses five fixed candidate families per failed execution, whereas AgentBench applies only operators compatible with the diagnosed failure and environment state, producing one to five candidates per failure.}
\label{tab:repair_operators}
\small
\setlength{\tabcolsep}{4.5pt}
\begin{adjustbox}{max width=\linewidth}
\begin{tabular}{ll}
\toprule
Environment & Repair operator \\
\midrule
2WikiMultiHopQA & Rewrite retrieval query \\
& Increase retrieval budget \\
& Add multihop decomposition \\
& Add evidence verification \\
& Add final-answer check \\
\midrule
AgentBench & Add precondition or verification check \\
& Insert tool call \\
& Patch tool arguments \\
& Replace tool call \\
& Replan from step \\
& Revise final answer \\
\bottomrule
\end{tabular}
\end{adjustbox}
\end{table}

Each repair candidate contains a repair type, a target or restart step, and a structured intervention describing the modification to be applied. The five 2WikiMultiHopQA candidates are instantiated deterministically from the failed retrieval trace. AgentBench uses Qwen3.5-27B to instantiate candidate content under constrained repair schemas; tool-oriented repairs additionally specify the replacement tool call or patched arguments required by the environment. Candidates are filtered for operator applicability, schema validity, and duplicate counterfactual content before replay. The final AgentBench group size of one to five candidates can therefore reflect operator applicability, validation and deduplication, the configured candidate cap, and quota-tail handling during production.

\subsection{Production diagnosis and candidate prompts}
\label{app:production_prompts}

The Software supplement includes \texttt{prompts/build\_messages.py}, the original system text and the primary and JSON-retry message builders. The Data supplement includes example input JSON and table-level benchmark summaries. The review release covers these materials. Access to the full replay corpus and trained CAWM adapters is outside this release.

\paragraph{Diagnosis.}
The user message contains the task, original failure status and note, final answer, valid step IDs, evidence cards, structured signals and enumerated diagnostic candidates. The 2Wiki feature extractor uses the observable failed trace. AgentBench can include the original failed execution's native reward and status in its step summaries. Post-intervention trajectories and labels are excluded. The system message is reproduced below.

\begin{quote}
\small\raggedright
You are AgentBlackBox's constrained failure localizer and root-cause diagnoser. Return compact JSON only. Do not use markdown fences. You are NOT allowed to invent new failure families or subtypes. You must select exactly one candidate\_id from diagnostic\_candidates, or choose the unknown candidate if the evidence is insufficient. The selected candidate determines the localized failure step and taxonomy. LOCALIZATION DEFINITION: choose the earliest agent-owned step that causally committed the trajectory to an incorrect or unrecoverable path. Do not choose a later tool result, calculation, user acknowledgement, final summary, or termination event when it merely exposes or propagates an earlier agent error. A tool returning success, a user expressing satisfaction, or user\_stop does not prove that the original task constraints were satisfied. Your explanation must diagnose why the selected earliest causal step produced the failed outcome. Your JSON must be one object with exactly these fields: selected\_candidate\_id, root\_cause\_explanation, supporting\_evidence\_ids, counterfactual\_hypothesis, confidence. Keep root\_cause\_explanation under 80 words. Keep counterfactual\_hypothesis under 50 words.
\end{quote}

\paragraph{AgentBench repair proposals.}
The user message supplies the task, validated localization and diagnosis, allowed repair IDs and types, tool schemas, evidence cards, and requested repair count. The JSON response contains \texttt{ranked\_repairs}. Each entry specifies \texttt{repair\_id}, \texttt{repair\_type}, the proposed intervention, rationale, expected effect, supporting evidence IDs, confidence, and intervention overrides. Tool overrides must be grounded in the original evidence and match the closed schema. The production runner preserves the candidate's declared replay boundary. The system message is reproduced below.

\begin{quote}
\small\raggedright
You are AgentBlackBox's constrained repair ranker and structured repair generator. Return compact JSON only, without markdown fences. Rank repairs from the provided closed candidate set; never invent repair IDs or repair types. Prefer the smallest intervention that addresses the localized earliest cause. For a tool repair, return a complete call matching the selected tool schema. Never repeat the original failed call as an argument patch. In multi-action tasks, do not repair one action by deleting another still-required action. A repair is only a hypothesis until execution-based replay validates it.
\end{quote}

The diagnosis and repair builders each offer one compact JSON retry when parsing fails. Production AgentBench rejects unknown or fallback diagnoses and nonvalidated repairs. The archived diagnosis and AgentBench proposal defaults use temperature 0 and a 4,096-token cap. For 2Wiki, the proposal stage instantiates R1--R5 deterministically. It rewrites the latest query using visible evidence, doubles the retrieval budget, adds multihop decomposition, adds evidence verification, or adds a final-answer check. The original gold answer is used by the scheduler and verifier. The compact prompts and operator rules in the Software supplement are reusable with prepared feature payloads.

\subsection{Restoring and Verifying the Replay State}

Counterfactual replay restores the candidate's verified pre-intervention condition by starting a fresh environment/session and replaying the retained original prefix $h_{ik}$ to the candidate's restart boundary. The system then applies exactly one repair $r_{ik}$ and continues execution. It does not restore an opaque full-system snapshot.

Verification is environment specific. For 2WikiMultiHopQA, replay uses the frozen corpus and retriever configuration together with prefix-identity checks. DBBench starts a fresh session, replays the original prefix, and checks task identity, tool schema, and canonicalized observations. OSBench additionally uses the environment-seed contract and requires agreement of the non-empty replayed prefix after canonicalization. Canonicalization removes transport-specific identifiers and normalizes line endings, temporary database namespaces, and file-listing timestamps without discarding task-relevant values.

A branch is retained only when its source failure, restart boundary, intervention, and replayed prefix can be aligned with the intended counterfactual. Integrity or provenance failures are excluded from scientific evaluation rather than labeled as unsuccessful repairs. By contrast, a well-formed candidate that executes under the native interface but fails the task evaluator is retained with $y_{ik}=0$. Thus, negative examples are validly executed but unsuccessful counterfactuals, not replay failures.

\subsection{Replay-Verified Supervision and Target Serialization}

For each retained branch, the pre-execution CAWM input is
\[
x_{ik}=(q_i,h_{ik},d_i,r_{ik}),
\]
where $q_i$ is the task, $h_{ik}$ is the candidate-specific retained prefix, $d_i$ is the structured diagnosis of the observed failure, and $r_{ik}$ is the candidate repair. Replay-dependent fields such as counterfactual success, reward, evaluator output, or repair-ranking labels are never included in $x_{ik}$.

The full CAWM target $z_{ik}$ serializes the canonical terminal-outcome record before the replay-observed post-intervention trajectory $\tau_{ik}^{\mathrm{post}}$. Prompt tokens are masked from the causal language-modeling objective, so $\mathcal{L}_{\mathrm{gen}}$ is the model's mean loss over supervised target tokens. When the combined training sequence exceeds the 4,096-token limit, truncation preserves the outcome-first target prefix and removes target-tail tokens first; if further truncation is required, the prompt is left-truncated. This ordering preserves the canonical outcome decision used for scoring.

Successful and unsuccessful branches from the same failed execution additionally define within-group ranking supervision. For each mixed repair group $i$,
\[
\mathcal{P}_i=\{(k^{+},k^{-}) : y_{ik^{+}}=1,\; y_{ik^{-}}=0\}
\]
contains all successful--unsuccessful candidate pairs. Pairwise losses are averaged within each group before averaging across mixed groups, preventing failures with more candidate pairs from receiving disproportionate ranking weight.

The ablations alter this serialization explicitly. Future-only training removes the terminal-outcome target and retains only the replay trajectory. Outcome-only training retains only the terminal-outcome target. The \emph{w/o direct outcome supervision} variant deletes \texttt{final\_outcome} and disables the auxiliary binary outcome loss while retaining future generation and replay-outcome-derived ranking pairs. The latter therefore removes direct outcome-prediction supervision, not all uses of replay outcome labels.

\subsection{Outcome Margin and Joint CAWM Objective}

CAWM derives its repair-success score directly from the autoregressive model at the canonical outcome decision. Let the success and failure alternatives share a common serialized prefix, and let the first token at which the two alternatives differ define the decision position. We denote the logits assigned to the corresponding alternatives by $\ell^{\mathrm{succ}}_{ik}$ and $\ell^{\mathrm{fail}}_{ik}$. The repair-success margin is
\[
m_{ik}=\ell^{\mathrm{succ}}_{ik}-\ell^{\mathrm{fail}}_{ik},
\]
and the associated probability is
\[
p_{ik}=\operatorname{sigmoid}(m_{ik}).
\]
Scoring conditions on $x_{ik}$ and the fixed common outcome prefix only; the model does not first generate a future trajectory and then rescore that generated trajectory.

The direct terminal-outcome loss is
\[
\begin{aligned}
\mathcal{L}_{\mathrm{out}}(i,k)
&=
-y_{ik}\log p_{ik}
\\[-2pt]
&\quad
-(1-y_{ik})\log(1-p_{ik}).
\end{aligned}
\]
For a successful--unsuccessful pair $(k^{+},k^{-})\in\mathcal{P}_i$, the pairwise RankNet loss is
\[
\begin{gathered}
\mathcal{L}_{\mathrm{rank}}(i,k^{+},k^{-})\\[-2pt]
=-\log \operatorname{sigmoid}\!\bigl(m_{ik^{+}}-m_{ik^{-}}\bigr).
\end{gathered}
\]

Together with the target-token generation loss $\mathcal{L}_{\mathrm{gen}}$, CAWM is trained with
\[
\begin{aligned}
\mathcal{L}
&=
\mathbb{E}_{(i,k)}
\left[
\mathcal{L}_{\mathrm{gen}}(i,k)
+
\lambda_{\mathrm{out}}\mathcal{L}_{\mathrm{out}}(i,k)
\right]
\\[-2pt]
&\quad+
\mu_{\mathrm{rank}}
\mathbb{E}_{i\in\mathcal{M}}
\left[
\frac{1}{|\mathcal{P}_i|}
\sum_{(k^{+},k^{-})\in\mathcal{P}_i}
\right.
\\[-2pt]
&\hspace{6em}\left.
\mathcal{L}_{\mathrm{rank}}(i,k^{+},k^{-})
\right].
\end{aligned}
\]
where $\mathcal{M}$ denotes the set of mixed repair groups. Candidate-level training items compute the generation and direct-outcome terms. Ranking items contain successful--unsuccessful pairs from the same repair group and compute the score-only pairwise term. All-success and all-failure groups contribute candidate-level losses but no ranking items.

\subsection{Inference-Time Repair Selection}

At inference time, no counterfactual branch is executed before scoring. CAWM receives each candidate input $x_{ik}$ independently, computes the shared margin $m_{ik}$ and success probability $p_{ik}=\operatorname{sigmoid}(m_{ik})$, and ranks candidates primarily by $p_{ik}$. Exact ties use deterministic keys based on predicted-reward metadata, original rank, and a stable identifier; replay outcomes are never used.

Top-1 executes one candidate. For Top-$k$, each trial starts from its own verified pre-intervention condition. Figure~\ref{fig:recovery_execution_tradeoff} uses the full cap of $\min(k,K_i)$ trials. Appendix~\ref{app:execution_budgets} also counts attempts up to the first evaluator-confirmed success.

\subsection{Baseline Implementations}

The simple baselines use only training-split information and pre-execution candidate features. The AgentBench prior is fitted separately by domain. For type $t$ in domain $d$, its probability is $(S_{dt}+5p_d)/(N_{dt}+5)$, where $S_{dt}$ and $N_{dt}$ are training successes and candidates and $p_d$ is domain training prevalence. An unseen type receives $p_d$. XGBoost uses a \texttt{DictVectorizer} representation of structured pre-execution features and an \texttt{XGBClassifier} with 300 trees, depth 4, learning rate 0.05, subsample and column-subsample rates of 0.85, minimum child weight 2, $\ell_2$ regularization 2, histogram tree construction, and class weighting by the training negative-to-positive ratio. The Random baseline averages uniformly over permutations without replacement within each final candidate group. Its mixed-group metrics and recovery curves use the same pool (Appendix~\ref{app:policy_curves}).

LLM-as-a-Judge uses an unfine-tuned WebWorld-32B judge over the task, observed failure context, diagnosis, and candidate repair, producing a direct continuous success score without generating a counterfactual future. WMA-style WM learns the repair-conditioned future trajectory and applies a fixed terminal scorer to that predicted future; its future generator is not trained with CAWM's auxiliary outcome or ranking objectives. AgentRM-style RM uses a scalar reward-model head trained with binary repair-success supervision and does not generate a post-repair trajectory. Outcome-only SFT uses the CAWM backbone and input format but trains only on the terminal-outcome target; continuous scores are obtained from the same canonical success/failure token margin.

The Direct repair ranker is distinct from the Rank-only CAWM ablation. The direct ranker jointly presents two repairs from the same failure, learns an A-versus-B preference, and aggregates pairwise log-odds into a group ranking. Rank-only CAWM instead scores each candidate independently with the canonical outcome margin and trains those margins with successful--unsuccessful RankNet pairs. Future-only SFT trains only on replay-observed post-repair trajectories. In the original benchmark tables, all trained neural comparison models and ablations---including Outcome-only SFT, Future-only SFT, Direct repair ranking, Rank-only CAWM, the three two-objective variants, the diagnosis/context ablations, WMA-style WM, and AgentRM-style RM---use a single training run with seed 42 and are evaluated from their end-of-training final adapter or method-specific final checkpoint. LLM-as-a-Judge is unfine-tuned and evaluated deterministically with evaluator seed 42. The repeated-seed objective comparison is detailed in Appendix~\ref{app:future_pair}. These baselines use the same train/development/test partitions as CAWM and never consume replay outcomes from the held-out test set as model inputs.

\section{Counterfactual Corpus Construction and Quality Control}
\label{app:corpus_qc}

This section provides additional details on the construction and verification of the replay-verified counterfactual corpora used to train and evaluate CAWM. Table~\ref{tab:full_corpus_stats} reports the complete split-level statistics underlying the compact summary in Table~\ref{tab:corpus_stats}; we further document production, branch-level quality control, and split integrity.

\begin{table*}[t]
\centering
\caption{Complete replay-verified corpus statistics. Splits are disjoint at the native-instance level. Successful-branch percentages use branches; repairable/mixed-group percentages use failed executions. Brackets give candidate-count ranges; future turns are means.}
\label{tab:full_corpus_stats}
\small
\setlength{\tabcolsep}{2.6pt}
\begin{adjustbox}{max width=\textwidth}
\begin{tabular}{@{}lrrrrrrrr@{}}
\toprule
Split & \thdr{Native\\instances} & \thdr{Failed\\executions} & \thdr{Verified\\branches} & \thdr{Branches/\\execution} & \thdr{Successful\\branches} & \thdr{Repairable\\groups} & \thdr{Mixed\\groups} & \thdr{Future\\turns} \\
\midrule
\multicolumn{9}{@{}l}{\textit{2WikiMultiHopQA}} \\
Train & 13,999 & 13,999 & 69,995 & 5.00 & \thdr{3,875\\{}(5.5\%)} & \thdr{2,349\\{}(16.8\%)} & \thdr{2,313\\{}(16.5\%)} & 1.97 \\
Dev & 3,000 & 3,000 & 15,000 & 5.00 & \thdr{867\\{}(5.8\%)} & \thdr{504\\{}(16.8\%)} & \thdr{496\\{}(16.5\%)} & 1.97 \\
Test & 3,001 & 3,001 & 15,005 & 5.00 & \thdr{849\\{}(5.7\%)} & \thdr{503\\{}(16.8\%)} & \thdr{494\\{}(16.5\%)} & 1.97 \\
\midrule
\multicolumn{9}{@{}l}{\textit{DBBench}} \\
Train & 124 & 2,416 & 7,023 & \thdr{2.91\\{}[1--5]} & \thdr{698\\{}(9.9\%)} & \thdr{378\\{}(15.6\%)} & \thdr{312\\{}(12.9\%)} & 6.20 \\
Dev & 27 & 529 & 1,539 & \thdr{2.91\\{}[1--5]} & \thdr{202\\{}(13.1\%)} & \thdr{97\\{}(18.3\%)} & \thdr{63\\{}(11.9\%)} & 5.83 \\
Test & 26 & 485 & 1,438 & \thdr{2.96\\{}[1--5]} & \thdr{104\\{}(7.2\%)} & \thdr{70\\{}(14.4\%)} & \thdr{54\\{}(11.1\%)} & 5.43 \\
\midrule
\multicolumn{9}{@{}l}{\textit{OSBench}} \\
Train & 76 & 2,533 & 7,073 & \thdr{2.79\\{}[1--5]} & \thdr{456\\{}(6.4\%)} & \thdr{326\\{}(12.9\%)} & \thdr{261\\{}(10.3\%)} & 3.85 \\
Dev & 16 & 425 & 1,460 & \thdr{3.44\\{}[1--5]} & \thdr{305\\{}(20.9\%)} & \thdr{186\\{}(43.8\%)} & \thdr{165\\{}(38.8\%)} & 3.09 \\
Test & 17 & 511 & 1,467 & \thdr{2.87\\{}[1--5]} & \thdr{111\\{}(7.6\%)} & \thdr{74\\{}(14.5\%)} & \thdr{63\\{}(12.3\%)} & 2.64 \\
\bottomrule
\end{tabular}
\end{adjustbox}
\end{table*}

\subsection{Corpus Construction}

For 2WikiMultiHopQA, we begin from agent executions produced under the fixed benchmark environment and identify failed executions eligible for counterfactual repair. From 26,502 task results processed during corpus construction, we retain 20,000 failed executions. Each failure is paired with the five repair operators described in Appendix~\ref{app:method_details}, yielding 100,000 counterfactual repair branches. Every branch is replayed from its verified intervention boundary and evaluated with the benchmark task evaluator. The final 2WikiMultiHopQA corpus therefore contains five replay-verified outcomes per failed execution.

AgentBench construction follows the same failure--repair--replay pipeline but uses diagnosis-dependent repair operators. Candidate counts vary from one to five because operator applicability, schema validation, duplicate-counterfactual filtering, the configured candidate cap, and quota-tail handling can all reduce the retained set. Production continues until the target number of verified counterfactual branches is reached for each environment, yielding 10,000 branches from DBBench and 10,000 from OSBench. These 20,000 branches are derived from 6,899 failed executions in total. Units that fail provenance, replay-integrity, or scientific-eligibility checks are excluded during production; validly executed repairs that simply fail the native task remain as negative branches.

Table~\ref{tab:construction_audit} summarizes the corpus-level production audit. The 1,046 AgentBench scientific exclusions are encountered during quota-filling and should not be interpreted as part of a simple retained-versus-rejected denominator: the production runner continues processing failures and candidates until reaching the target verified-branch count.

\begin{table}[t]
\centering
\caption{Corpus-construction and quality-control audit. A dash indicates that no directly comparable production count is used for that setting. Scientific exclusions in AgentBench occur during quota-filling and are not a denominator for computing a branch-retention rate.}
\label{tab:construction_audit}
\small
\setlength{\tabcolsep}{5.0pt}
\begin{adjustbox}{max width=\linewidth}
\begin{tabular}{lrr}
\toprule
Audit item & 2WikiMultiHopQA & AgentBench \\
\midrule
Initial task results processed & 26,502 & -- \\
Failed executions / repair groups & 20,000 & 6,899 \\
Candidate repairs per group & 5 & 1--5 \\
Final verified branches & 100,000 & 20,000 \\
Scientific exclusions during production & -- & 1,046 \\
Production hard failures & 0 & 0 \\
Semantic hard failures & 0 & 0 \\
\bottomrule
\end{tabular}
\end{adjustbox}
\end{table}

\subsection{Replay Verification and Provenance Checks}

A counterfactual branch is retained only when it can be associated with the intended failed execution, intervention boundary, and repair candidate. Each retained record contains identifiers linking the branch to its source failure together with the intervention metadata describing the intervention. Environment observations are canonicalized before downstream comparison so that formatting differences do not create artificial trajectory mismatches.

For 2WikiMultiHopQA, all 100,000 retained branches pass prefix verification against the corresponding pre-intervention history. For AgentBench, all 20,000 retained branches pass the required provenance, deduplication, and production-consistency checks. Branches that cannot be aligned with the intended source state, violate the expected intervention structure, or fail required semantic checks are excluded from the scientific corpus rather than assigned an outcome label.

The production audit records no hard pipeline failures or semantic hard failures among the final retained branches in either corpus. Importantly, terminal repair success is determined only after replay by the native task evaluator. Diagnostic confidence, repair confidence, repair rationale, and other upstream metadata are never used as substitutes for execution-grounded success labels.

\subsection{Split Integrity}

We split data at the native benchmark-instance level rather than at the counterfactual-branch level. All failed trajectories, diagnoses, repair candidates, and replay branches derived from the same native instance therefore remain in one partition. The 2WikiMultiHopQA builder groups by native question and stratifies by question type together with the repair-group outcome profile. AgentBench groups by the native key \texttt{task\_name + sample\_index} and stratifies by task name. The builders use a fixed deterministic split seed, preventing failures or branches from the same native instance from crossing splits.

For 2WikiMultiHopQA, train/development/test contain 13,999/3,000/3,001 native benchmark instances. DBBench contains 124/27/26 and OSBench 76/16/17 native instances. Because one native instance can generate multiple failed executions and repair branches, branch counts differ substantially from native-instance counts.

We additionally verify that both native benchmark identifiers and counterfactual repair-group identifiers have zero cross-split overlap. Table~\ref{tab:split_integrity} summarizes these checks.

\begin{table}[t]
\centering
\caption{Split-integrity checks. Overlap is measured pairwise across the train, development, and test partitions. All counterfactual branches derived from the same native benchmark instance are assigned to a single split.}
\label{tab:split_integrity}
\small
\setlength{\tabcolsep}{7.0pt}
\begin{adjustbox}{max width=\linewidth}
\begin{tabular}{lrr}
\toprule
Environment & Native-instance overlap & Repair-group overlap \\
\midrule
2WikiMultiHopQA & 0 & 0 \\
DBBench & 0 & 0 \\
OSBench & 0 & 0 \\
\bottomrule
\end{tabular}
\end{adjustbox}
\end{table}

Together, these checks support training CAWM on replay-verified counterfactual outcomes while keeping held-out evaluation separated at the task rather than branch level.

\section{Native-Instance Bootstrap Confidence Intervals}
\label{app:bootstrap_ci}

Table~\ref{tab:cawm_bootstrap_ci} gives single-model intervals for the held-out benchmark. The evaluation protocol specifies 1,000 percentile bootstrap draws with seed 42. One cluster is a 2Wiki question or the native AgentBench \texttt{task\_name + sample\_index}. All derived failures and branches from the selected task are resampled together. The reported test cohorts contain 3,001 2Wiki clusters, 26 DBBench clusters and 17 OSBench clusters.

\begin{table}[t]
\centering
\caption{Native-instance cluster-bootstrap 95\% confidence intervals for principal CAWM metrics on held-out test sets. Recovery@1 uses repairable failures unless explicitly labeled. AP intervals use the original fixed tie order.}
\label{tab:cawm_bootstrap_ci}
\small
\setlength{\tabcolsep}{4.0pt}
\begin{adjustbox}{max width=\linewidth}
\begin{tabular}{llcc}
\toprule
Environment & Metric & Point & 95\% CI \\
\midrule
2WikiMultiHopQA & AP & .733 & [.715,.763] \\
& Mixed Top-1 & .923 & [.900,.945] \\
& Mixed MRR & .957 & [.944,.969] \\
& Recovery@1 & .924 & [.901,.946] \\
& Recovery@1, all retained & .155 & [.142,.168] \\
\midrule
DBBench & AP & .573 & [.435,.713] \\
& Mixed Top-1 & .796 & [.648,.899] \\
& Mixed MRR & .883 & [.796,.932] \\
& Recovery@1 & .843 & [.752,.919] \\
\midrule
OSBench & AP & .554 & [.386,.714] \\
& Mixed Top-1 & .873 & [.793,.948] \\
& Mixed MRR & .918 & [.834,.965] \\
& Recovery@1 & .892 & [.822,.959] \\
\bottomrule
\end{tabular}
\end{adjustbox}
\end{table}

Of the 3,001 2Wiki questions, 456 are mixed with a successful first choice, 38 are mixed with an unsuccessful first choice, nine have all candidates succeed, and 2,498 have none succeed. In the mixed groups the first successful ranks 1--5 have counts 456, 28, 7, 1 and 2. We draw the four question counts jointly with a multinomial, then allocate the sampled mixed first-choice misses to ranks 2--5 in proportions 28:7:1:2. This gives mixed MRR $(456+28/2+7/3+1/4+2/5)/494=.957456$ and the 1,000-draw interval $[.944,.969]$. A 200,000-draw sensitivity check gives $[.944,.970]$. All selection and recovery ratios use the same sampled questions.

\paragraph{CAWM and Direct on mixed AgentBench groups.}
Both selectors rank the same candidates. If they recover $c$ and $d$ of $n$ mixed groups, respectively, the number $b$ recovered by both satisfies $\max(0,c+d-n)\leq b\leq\min(c,d)$. The two exclusive counts are $c-b$ and $d-b$ and differ by exactly $c-d$.

\begin{center}
\small
\setlength{\tabcolsep}{2.4pt}
\begin{tabular}{@{}lrrrr@{}}
\toprule
Domain & \thdr{Mixed\\groups} & \thdr{Hits\\CAWM/Direct} & \thdr{Exclusive counts\\CAWM/Direct} & \thdr{Net\\(pp)} \\
\midrule
DBBench & 54 & 43/41 & 2--13 / 0--11 & $+3.70$ \\
OSBench & 63 & 55/54 & 1--9 / 0--8 & $+1.59$ \\
Pooled & 117 & 98/95 & 3--22 / 0--19 & $+2.56$ \\
\bottomrule
\end{tabular}
\end{center}

The pooled row weights each mixed group equally. The endpoints of the two ranges correspond to three CAWM-only successes with zero Direct-only successes, or 22 with 19. These are bounds on counts. Estimating a confidence interval for the difference by resampling native tasks requires the paired outcomes within each of the 26 DBBench and 17 OSBench tasks. We report the difference descriptively.

\paragraph{Paired comparison with the fixed 2Wiki operator.}
Each retained 2Wiki question contributes one failure group. On the 494 mixed questions CAWM wins on between 32 and 70 questions that the fixed final-answer check misses, and loses on between 0 and 38. For each feasible overlap we compute the exact two-sided McNemar test by conditioning on the number of discordant questions. The largest $p$ is .002685, at 70 wins and 38 losses. Even allowing for selection among five fixed operators, the Bonferroni upper bound is .0135. Against Direct (456 versus 439), the maximum $p$ is .0966.

\section{Full Terminal-Outcome Prediction Results}
\label{app:outcome_results}

Table~\ref{tab:full_outcome_results} gives threshold metrics, discrimination and calibration on the held-out pools. Balanced accuracy, F1 and MCC use the 0.5 probability threshold. AUROC gives tied scores half credit. Table~\ref{tab:outcome_prediction} reports AP by increasing recall once for each distinct score. The learned-model comparison and ablations in the appendix use the original deterministic within-tie order unless specified otherwise. The appendix gives both conventions separately wherever both exports are available. Brier score measures squared probability error. ECE uses ten equal-width probability bins.

\begin{table*}[t]
\centering
\caption{Full terminal-outcome prediction results on held-out test sets. Higher is better for balanced accuracy, F1, MCC, AUROC, and AP; lower is better for Brier score and ECE. The AP columns use a fixed candidate order within ties and a common score threshold, respectively. A dash denotes an unavailable export. Bold in the fixed-order column compares the learned models.}
\label{tab:full_outcome_results}
\small
\setlength{\tabcolsep}{3.2pt}
\begin{adjustbox}{max width=\linewidth}
\begin{tabular}{llrrrrrrrr}
\toprule
Environment & Method & Bal. Acc. $\uparrow$ & F1 $\uparrow$ & MCC $\uparrow$ & AUROC $\uparrow$ & \thdr{AP\\fixed order} & \thdr{AP\\grouped} & Brier $\downarrow$ & ECE $\downarrow$ \\
\midrule
2WikiMultiHopQA
& XGBoost & .642 & .299 & .254 & .747 & .221 & -- & .046 & .029 \\
& LLM-as-a-Judge & .725 & .411 & .376 & .856 & .413 & -- & .039 & .058 \\
& WMA-style WM & .733 & .466 & .433 & .873 & .448 & -- & .038 & .057 \\
& AgentRM-style RM & .769 & .548 & .521 & .922 & .532 & -- & .037 & .031 \\
& Outcome-only SFT & \textbf{.793} & .636 & .616 & .943 & .613 & -- & .032 & .027 \\
& CAWM & .791 & \textbf{.665} & \textbf{.653} & \textbf{.964} & \textbf{.733} & .73298 & \textbf{.028} & \textbf{.022} \\
\midrule
DBBench
& Repair-type prior & .500 & .000 & .000 & .616 & -- & .09988 & .066 & \textbf{.016} \\
& XGBoost & .611 & .245 & .176 & .700 & .185 & -- & .059 & .021 \\
& LLM-as-a-Judge & .653 & .356 & .306 & .769 & .299 & -- & .058 & .058 \\
& WMA-style WM & .686 & .376 & .323 & .774 & .367 & -- & .051 & .037 \\
& AgentRM-style RM & .695 & .439 & .396 & .811 & .418 & -- & .048 & .029 \\
& Outcome-only SFT & .732 & .486 & .445 & .832 & .495 & -- & .042 & .028 \\
& CAWM & \textbf{.741} & \textbf{.544} & \textbf{.512} & \textbf{.855} & \textbf{.573} & .57350 & \textbf{.038} & .022 \\
\midrule
OSBench
& Repair-type prior & .500 & .000 & .000 & .573 & -- & .08453 & .069 & \textbf{.018} \\
& XGBoost & .619 & .266 & .198 & .694 & .202 & -- & .063 & .023 \\
& LLM-as-a-Judge & .632 & .351 & .314 & .742 & .291 & -- & .058 & .049 \\
& WMA-style WM & .656 & .398 & .363 & .746 & .335 & -- & .054 & .042 \\
& AgentRM-style RM & .677 & .415 & .370 & .777 & .376 & -- & .054 & .027 \\
& Outcome-only SFT & .699 & .447 & .403 & .818 & .424 & -- & .049 & .028 \\
& CAWM & \textbf{.739} & \textbf{.549} & \textbf{.518} & \textbf{.828} & \textbf{.554} & .55484 & \textbf{.039} & .027 \\
\bottomrule
\end{tabular}
\end{adjustbox}
\end{table*}

CAWM has the highest F1, MCC and AUROC and lowest Brier score in each domain. Its fixed-order AP values before rounding are .73298, .57298 and .55406. Of 15,005, 1,438 and 1,467 candidates, respectively, 0, 20 and 27 belong to an exact-score tie. Grouped AP is unchanged on 2Wiki and increases by .00052 on DBBench and .00078 on OSBench. These counts concern individual candidates across the domain. Appendix~\ref{app:screening_paths} measures highest-score ties within a failure. All six type-prior probabilities are below .5 in each AgentBench domain, giving (TP, FP, FN, TN) counts of (0, 0, 104, 1,334) on DBBench and (0, 0, 111, 1,356) on OSBench. We assign MCC zero for constant predictions. Brier/ECE are .06640/.01623 and .06949/.01786. The Data supplement gives the type-level counts.

These results reinforce the main finding that joint future, outcome, and ranking supervision improves terminal repair-success prediction. In particular, Outcome-only SFT remains the strongest learned baseline on most metrics, while CAWM improves both discrimination and the overall probabilistic error measured by Brier score.

\section{Full Post-Repair Dynamics Results}
\label{app:dynamics_results}

Tables~\ref{tab:full_dynamics_local} and~\ref{tab:full_dynamics_trajectory} report the complete post-repair trajectory-fidelity results on the held-out test sets. We evaluate local transition fidelity and longer-horizon trajectory agreement. In addition to the metrics reported in Table~\ref{tab:dynamics}, evaluation includes schema validity, tool-name accuracy, argument exact match, trajectory-length match, tool-sequence exact match, and full-trajectory exact match.

The evaluator uses metric-specific eligibility rather than forcing every malformed or empty generation into every local metric. Schema validity is evaluated on all generated outputs. First-action exact match, action-kind accuracy, and next-observation match are computed only when the required gold and predicted trajectory elements are present; otherwise the metric is undefined for that branch and excluded from that metric's denominator. Tool-name and argument accuracy additionally require a gold first-step tool call. Sequence-level measures operate on the available predicted sequence, including empty predicted sequences where defined. Tool-sequence similarity is computed from normalized Levenshtein similarity, with the corresponding exact-match metric reported separately. For intervention types that explicitly prescribe the repaired first action, First Action EM partly measures faithful realization of the intervention; next-observation and later-trajectory metrics provide a stronger test of environment dynamics.

\begin{table*}[t]
\centering
\caption{Post-repair action- and observation-level fidelity on held-out test sets. Schema denotes output-schema validity; First Act. is first-action exact match; Act. Kind is action-kind accuracy; Tool Name is tool-name accuracy; Args is argument exact match; and Next Obs. is canonicalized next-observation match. Schema is valid outputs / all candidates. Next Obs. gives exact hits / branches with both required elements.}
\label{tab:full_dynamics_local}
\small
\setlength{\tabcolsep}{3.0pt}
\begin{adjustbox}{max width=\linewidth}
\begin{tabular}{llrrrrrr}
\toprule
Environment & Method & \thdr{Schema\\valid/all (rate)} & \thdr{First Act.\\$\uparrow$} & \thdr{Act. Kind\\$\uparrow$} & \thdr{Tool Name\\$\uparrow$} & Args $\uparrow$ & \thdr{Next Obs.\\hits/eligible (rate)} \\
\midrule
2WikiMultiHopQA
& WebWorld-32B zero-shot & 10,428/15,005 (.695) & .532 & .862 & .883 & .776 & 3,377/10,202 (.331) \\
& WMA-style WM & 11,584/15,005 (.772) & .690 & .935 & .951 & .878 & 4,783/11,280 (.424) \\
& Future-only SFT & 12,649/15,005 (\textbf{.843}) & \textbf{.777} & .967 & \textbf{.980} & \textbf{.953} & 5,953/12,350 (\textbf{.482}) \\
& CAWM & 12,334/15,005 (.822) & .756 & \textbf{.971} & .979 & .943 & 5,736/12,000 (.478) \\
\midrule
DBBench
& WebWorld-32B zero-shot & 915/1,438 (.636) & .341 & .813 & .857 & .692 & 272/890 (.306) \\
& WMA-style WM & 1,084/1,438 (.754) & .472 & .903 & .926 & .839 & 464/1,050 (.442) \\
& Future-only SFT & 1,204/1,438 (\textbf{.837}) & .502 & \textbf{.943} & \textbf{.968} & .879 & 606/1,175 (\textbf{.516}) \\
& CAWM & 1,181/1,438 (.821) & \textbf{.511} & .930 & .965 & \textbf{.914} & 552/1,150 (.480) \\
\midrule
OSBench
& WebWorld-32B zero-shot & 974/1,467 (.664) & .441 & .860 & .863 & .744 & 371/945 (.393) \\
& WMA-style WM & 1,174/1,467 (.800) & .555 & .942 & .941 & .877 & 614/1,140 (.539) \\
& Future-only SFT & 1,314/1,467 (\textbf{.896}) & \textbf{.639} & \textbf{.963} & .980 & .922 & 736/1,280 (\textbf{.575}) \\
& CAWM & 1,292/1,467 (.881) & .612 & .960 & \textbf{.986} & \textbf{.945} & 709/1,260 (.563) \\
\bottomrule
\end{tabular}
\end{adjustbox}
\end{table*}

\begin{table*}[t]
\centering
\caption{Post-repair trajectory-level fidelity on held-out test sets. Length denotes trajectory-length match; Tool-Seq. Exact and Tool-Seq. Sim. measure exact and similarity-based agreement of tool sequences; Traj. Edit Sim. measures trajectory edit similarity; and Full Traj. Exact requires an exact match of the complete predicted post-repair trajectory. Best values within each environment are shown in bold.}
\label{tab:full_dynamics_trajectory}
\small
\setlength{\tabcolsep}{3.0pt}
\begin{adjustbox}{max width=\linewidth}
\begin{tabular}{llrrrrr}
\toprule
Environment & Method & Length $\uparrow$ & \thdr{Tool-Seq.\\Exact $\uparrow$} & \thdr{Tool-Seq.\\Sim. $\uparrow$} & \thdr{Traj. Edit\\Sim. $\uparrow$} & \thdr{Full Traj.\\Exact $\uparrow$} \\
\midrule
2WikiMultiHopQA
& WebWorld-32B zero-shot & .532 & .474 & .599 & .180 & .080 \\
& WMA-style WM & .681 & .644 & .731 & .286 & .170 \\
& Future-only SFT & \textbf{.792} & \textbf{.753} & \textbf{.798} & \textbf{.305} & \textbf{.220} \\
& CAWM & .771 & .732 & .773 & .285 & .216 \\
\midrule
DBBench
& WebWorld-32B zero-shot & .430 & .407 & .616 & .177 & .080 \\
& WMA-style WM & .562 & .606 & .776 & .225 & .140 \\
& Future-only SFT & \textbf{.664} & .703 & \textbf{.815} & .262 & .180 \\
& CAWM & .625 & \textbf{.718} & .805 & \textbf{.264} & \textbf{.190} \\
\midrule
OSBench
& WebWorld-32B zero-shot & .495 & .522 & .727 & .235 & .110 \\
& WMA-style WM & .666 & .753 & .866 & .314 & .190 \\
& Future-only SFT & .717 & .802 & \textbf{.897} & \textbf{.334} & .220 \\
& CAWM & \textbf{.734} & \textbf{.829} & .883 & .328 & \textbf{.240} \\
\bottomrule
\end{tabular}
\end{adjustbox}
\end{table*}

The complete results reinforce the pattern observed in the main paper. Task-specific counterfactual training substantially improves post-repair dynamics modeling over the zero-shot backbone and generally improves over the WMA-style baseline. Future-only SFT achieves the strongest trajectory fidelity on many metrics, particularly on 2WikiMultiHopQA, which is expected because it is optimized exclusively for future-trajectory generation. CAWM nevertheless remains competitive across both local and trajectory-level metrics and achieves the best result on several measures, including action-kind accuracy on 2WikiMultiHopQA, first-action exact match on DBBench, and several structured trajectory metrics in the two AgentBench environments.

These results show that CAWM's stronger outcome prediction and repair selection are accompanied by competitive, though not uniformly best, post-repair trajectory fidelity. The joint objective remains close to a dedicated future-prediction model on many dynamics metrics while also learning task-level outcomes and within-failure ranking.

\section{Full Repair-Selection Results}
\label{app:selection_results}

The main paper reports the strongest repair-selection comparisons in Table~\ref{tab:repair_selection}; Table~\ref{tab:full_repair_selection} gives the complete baseline set. We additionally report CAWM ranking diagnostics and the full numerical execution-budget results. Mixed-group metrics are computed only on failures containing both successful and unsuccessful candidate repairs, whereas Recovery@$k$ is computed over all repairable failures, including groups in which every available repair succeeds.

\begin{table*}[t]
\centering
\caption{Repair selection on mixed held-out groups, reported as Top-1/MRR. The fixed final-answer check attains the highest 2Wiki Top-1 possible for any single global type order. Random is the analytic expectation on the same verified pools as Table~\ref{tab:policy_curves}. Underlining marks the strongest learned comparator, including ties.}
\label{tab:full_repair_selection}
\small
\setlength{\tabcolsep}{5.0pt}
\begin{adjustbox}{max width=\textwidth}
\begin{tabular}{@{}lrrr@{}}
\toprule
Method & 2Wiki & DBBench & OSBench \\
\midrule
Uniform random & .3255\,/\,.5650 & .4355\,/\,.6688 & .4960\,/\,.7246 \\
27B proposer-first (Top-1) & -- & .722\,/\,-- & .825\,/\,-- \\
Fixed final-answer check (R5) & .858\,/\,-- & -- & -- \\
XGBoost & .551\,/\,.733 & .537\,/\,.750 & .603\,/\,.771 \\
LLM-as-a-Judge & .773\,/\,.868 & .630\,/\,.815 & .714\,/\,.842 \\
WMA-style WM & .781\,/\,.880 & .685\,/\,.826 & .746\,/\,.856 \\
AgentRM-style RM & .834\,/\,.905 & .685\,/\,.811 & .810\,/\,.882 \\
Outcome-only SFT & .877\,/\,.938 & \underline{.759}\,/\,.852 & .841\,/\,.896 \\
Direct repair ranker & \underline{.889}\,/\,\underline{.942} & \underline{.759}\,/\,\underline{.861} & \underline{.857}\,/\,\underline{.902} \\
\textbf{CAWM} & \textbf{.923}\,/\,\textbf{.957} & \textbf{.796}\,/\,\textbf{.883} & \textbf{.873}\,/\,\textbf{.918} \\
Oracle & 1.000\,/\,1.000 & 1.000\,/\,1.000 & 1.000\,/\,1.000 \\
\bottomrule
\end{tabular}
\end{adjustbox}
\end{table*}

\noindent Each 2Wiki question has one candidate per type. A global type prior that breaks ties by a fixed ordering of types therefore makes the same first choice for every question. Subtracting the nine all-success groups from the type totals in Table~\ref{tab:repair_type_results} gives 38, 87, 85, 170 and 424 mixed-group hits for R1--R5, respectively. R5 attains this ceiling with 424/494 mixed groups (.858), 433/503 repairable groups and 433/3,001 retained failures. The earlier .350 would require 173 mixed-group hits, outside this set.

All five types have the same training support (13,999 each), so common additive smoothing preserves the order of their training success counts. With 3,875 positive training branches, at least 1,938 R5 successes would suffice to rank it first. A prior ranking R5 first has exactly the one-trial results above. The available training summary records the pooled positive count. The ceiling holds for every fitted type order, including orders with a different first choice.

\begin{table*}[t]
\centering
\caption{Extended CAWM repair-selection results on held-out test sets. Repairable groups contain at least one successful candidate, while mixed groups contain both successful and unsuccessful candidates. Mixed Top-1, MRR, and NDCG evaluate within-failure discrimination. Recovery@$k$ is the fraction of repairable groups for which at least one successful repair appears among the top $k$ ranked candidates.}
\label{tab:extended_selection_results}
\small
\setlength{\tabcolsep}{3.0pt}
\begin{adjustbox}{max width=\linewidth}
\begin{tabular}{lrrrrrrrr}
\toprule
Environment & Repairable & Mixed & \thdr{Mixed\\Top-1 $\uparrow$} & \thdr{Mixed\\MRR $\uparrow$} & \thdr{Mixed\\NDCG $\uparrow$} & \thdr{Recovery\\@1 $\uparrow$} & \thdr{Recovery\\@2 $\uparrow$} & \thdr{Recovery\\@3 $\uparrow$} \\
\midrule
2WikiMultiHopQA & 503 & 494 & .923 & .957 & .962 & .924 & .980 & .994 \\
DBBench & 70 & 54 & .796 & .883 & .920 & .843 & .943 & .986 \\
OSBench & 74 & 63 & .873 & .918 & .940 & .892 & .919 & .973 \\
\bottomrule
\end{tabular}
\end{adjustbox}
\end{table*}

The extended ranking metrics are consistent with the mixed-group Top-1 and MRR results reported in the main paper. CAWM reaches mixed-group NDCG of .962 on 2WikiMultiHopQA, .920 on DBBench, and .940 on OSBench, indicating that successful repairs are generally concentrated near the top of the ranked candidate lists even when the top-ranked candidate is not successful.

Recovery@$k$ additionally measures the fraction of failures with at least one successful repair that can be recovered under a bounded real-environment execution budget. With only the top-ranked repair, CAWM recovers 92.4\% of repairable failures on 2WikiMultiHopQA, 84.3\% on DBBench, and 89.2\% on OSBench. Expanding the budget to up to the top two available candidates increases recovery to 98.0\%, 94.3\%, and 91.9\%, respectively, while using up to the top three available candidates reaches 99.4\%, 98.6\%, and 97.3\%. Thus, most available recovery is concentrated among the highest-ranked repairs.

The difference between mixed-group Top-1 and Recovery@1 reflects their different evaluation populations. Mixed-group Top-1 excludes all-success repair groups because they do not require discrimination, whereas Recovery@1 includes every repairable failure. The latter corresponds to the Top-1 policy in Figure~\ref{fig:recovery_execution_tradeoff}, while the former isolates the model's ability to distinguish successful from unsuccessful interventions within the same failure.

\subsection{Recovery and Execution Budgets}
\label{app:execution_budgets}

Table~\ref{tab:execution_efficiency} uses the original fixed-cap and exhaustive mean trial counts. On AgentBench, multiplying each published mean by its repairable-group denominator identifies a unique integer total at the printed precision. Each 2Wiki group has five candidates. Figure~\ref{fig:recovery_execution_tradeoff} uses these totals for its horizontal coordinates and the recovered counts for its vertical coordinates. The Data supplement includes the plotted counts.

\begin{table*}[t]
\centering
\caption{CAWM recovery and execution budgets. $H$ is the recovered count, $O$ the number of repairable failures and $F$ all retained failures. Trial totals and means use $O$. Fixed caps exhaust the available budget. Early stopping ends at the first verified success. Reductions compare fixed trials to exhaustive execution. A dash marks a fixed-cap total unavailable from the published means.}
\label{tab:execution_efficiency}
\small
\setlength{\tabcolsep}{4.4pt}
\begin{adjustbox}{max width=\textwidth}
\begin{tabular}{@{}lrrrrrrrr@{}}
\toprule
 & & \multicolumn{2}{c}{Recovery} & \multicolumn{2}{c}{Fixed trials} & \multicolumn{2}{c}{Trials to success or cap} & \thdr{Fixed trial}\\[-3pt]
Environment & Cap & $H/O$ & $H/F$ & Total & Mean & Total & Mean & saving (\%) \\
\midrule
2Wiki & 1 & 465/503 & 465/3,001 & 503 & 1.000 & 503 & 1.000 & 80.00 \\
 & 2 & 493/503 & 493/3,001 & 1,006 & 2.000 & 541 & 1.076 & 60.00 \\
 & 3 & 500/503 & 500/3,001 & 1,509 & 3.000 & 551 & 1.095 & 40.00 \\
 & 4 & 501/503 & 501/3,001 & 2,012 & 4.000 & 554 & 1.101 & 20.00 \\
 & 5 & 503/503 & 503/3,001 & 2,515 & 5.000 & 556 & 1.105 & 0.00 \\
\midrule
DBBench & 1 & 59/70 & 59/485 & 70 & 1.000 & 70 & 1.000 & 67.74 \\
 & 2 & 66/70 & 66/485 & 126 & 1.800 & 81 & 1.157 & 41.94 \\
 & 3 & 69/70 & 69/485 & 175 & 2.500 & 85 & 1.214 & 19.35 \\
 & 4 & 69/70 & 69/485 & -- & -- & 86 & 1.229 & -- \\
 & 5 & 70/70 & 70/485 & 217 & 3.100 & 87 & 1.243 & 0.00 \\
\midrule
OSBench & 1 & 66/74 & 66/511 & 74 & 1.000 & 74 & 1.000 & 64.25 \\
 & 2 & 68/74 & 68/511 & 139 & 1.878 & 82 & 1.108 & 32.85 \\
 & 3 & 72/74 & 72/511 & 178 & 2.405 & 88 & 1.189 & 14.01 \\
 & 4 & 74/74 & 74/511 & -- & -- & 90 & 1.216 & -- \\
 & 5 & 74/74 & 74/511 & 207 & 2.797 & 90 & 1.216 & 0.00 \\
\bottomrule
\end{tabular}
\end{adjustbox}
\end{table*}

\paragraph{Equal caps and verified early stopping on 2Wiki.}
On the 503 repairable groups, the numbers recovered by CAWM at caps one through five are 465, 493, 500, 501, and 503. For Direct, let $n_j$ count mixed groups whose first successful candidate occurs at rank $j$. The published results give $n_1=439$, $\sum_{j=1}^{5} n_j=494$, and $.9415 \leq \sum_{j=1}^{5} n_j/(494j) < .9425$ from the rounded MRR of .942. Enumerating the integer counts and adding the nine all-success groups bounds Direct's cumulative recoveries at two trials at 495--499. With evaluator-confirmed stopping at a cap of five, both orderings recover all 503. CAWM uses 556 trials in total (1.105 per repairable group), and the same constraints give 564--571 for Direct (1.121--1.135). The Direct ranges are bounds from published marginals. On all 3,001 retained failures, the corresponding means are 4.347 for CAWM and 4.350--4.352 for Direct. Each of the 2,498 unrepairable groups exhausts its five candidates.

\section{Objective and Context Ablations}
\label{app:objective_context_ablation}

We further analyze how the three CAWM training objectives interact and how much performance depends on failure-specific context. The main paper reports leave-one-component-out ablations; here we complement them with objective-combination experiments and a focused context comparison.

\subsection{Objective Combinations}

Table~\ref{tab:objective_combinations} evaluates different combinations of future-trajectory generation, direct terminal-outcome prediction, and within-group ranking. ``Outcome'' denotes the explicit terminal-outcome target together with its direct prediction loss; ``Rank'' denotes replay-outcome-derived pairwise ordering. Thus, Future + Rank removes direct outcome-prediction supervision but still uses replay labels to construct ranking pairs. Rank-only learns relative scores from within-failure pairs. Its AP measures how those scores order candidates across failures as well. We report terminal-outcome AP, mixed-group Top-1 and tool-sequence similarity. A dash indicates that the corresponding metric is not reported for that configuration.

\begin{table*}[t]
\centering
\caption{Objective ablations. Future is trajectory generation, Outcome the terminal target and loss, and Rank the within-group ranking loss. Mixed Top-1 gives hits/groups and the corresponding rate. AP uses the fixed within-tie order. Dashes mark metrics outside the evaluated outputs.}
\label{tab:objective_combinations}
\small
\setlength{\tabcolsep}{5.5pt}
\begin{adjustbox}{max width=\linewidth}
\begin{tabular}{llrrr}
\toprule
Environment & Objective configuration & AP $\uparrow$ & Mixed Top-1 $\uparrow$ & Tool-Seq. Sim. $\uparrow$ \\
\midrule
2WikiMultiHopQA
& Future only & -- & -- & \textbf{.798} \\
& Outcome only & .613 & 433/494 (.877) & -- \\
& Rank only & .599 & 438/494 (.887) & -- \\
& Future + Outcome & .707 & 426/494 (.862) & .773 \\
& Future + Rank & .623 & 439/494 (.889) & .763 \\
& Outcome + Rank & .663 & 441/494 (.893) & -- \\
& Full CAWM & \textbf{.733} & \textbf{456/494 (.923)} & .773 \\
\midrule
DBBench
& Future only & -- & -- & \textbf{.815} \\
& Outcome only & .495 & 41/54 (.759) & -- \\
& Rank only & .457 & 40/54 (.741) & -- \\
& Future + Outcome & .531 & 41/54 (.759) & .805 \\
& Future + Rank & .457 & 42/54 (.778) & .805 \\
& Outcome + Rank & .514 & 42/54 (.778) & -- \\
& Full CAWM & \textbf{.573} & \textbf{43/54 (.796)} & .805 \\
\midrule
OSBench
& Future only & -- & -- & \textbf{.897} \\
& Outcome only & .424 & 53/63 (.841) & -- \\
& Rank only & .401 & 52/63 (.825) & -- \\
& Future + Outcome & .539 & 54/63 (.857) & .884 \\
& Future + Rank & .443 & 52/63 (.825) & .880 \\
& Outcome + Rank & .464 & \textbf{55/63 (.873)} & -- \\
& Full CAWM & \textbf{.554} & \textbf{55/63 (.873)} & .883 \\
\bottomrule
\end{tabular}
\end{adjustbox}
\end{table*}

The group-weighted DBBench Top-1 for both Outcome + Rank and Future + Rank is 42/54 (.778). Averaging the per-task rates over 26 native tasks gives .780128 and .775000, respectively. The manuscript uses group-weighted Top-1 for both rows and retains native tasks as the unit for clustered uncertainty. On 2Wiki, in the absence of a ranking loss, the AP increase from .613 to .707 accompanies seven fewer first-choice successes. The matched Full versus Outcome + Rank results are in Appendix~\ref{app:future_pair}.

\subsection{Failure-Specific Context}

Table~\ref{tab:context_ablation} isolates the contribution of explicit failure-context fields. The full CAWM input contains the task, candidate-specific retained history, structured diagnosis, and candidate repair. Removing the diagnosis drops only the explicit $d_i$ field; the repair remains failure conditioned and can encode diagnosis-derived information. The task-and-repair-only setting removes the explicit retained history and diagnosis fields but still retains the failure-specific candidate repair.

\begin{table*}[t]
\centering
\caption{Ablation of failure-specific context. AP measures outcome discrimination, Mixed Top-1 gives hits/groups, and tool-sequence similarity measures trajectory fidelity. Dashes mark Top-1 counts unavailable at the stated denominator.}
\label{tab:context_ablation}
\small
\setlength{\tabcolsep}{6.0pt}
\begin{adjustbox}{max width=\linewidth}
\begin{tabular}{llrrr}
\toprule
Environment & Context configuration & AP $\uparrow$ & Mixed Top-1 $\uparrow$ & Tool-Seq. Sim. $\uparrow$ \\
\midrule
2WikiMultiHopQA
& Full CAWM & \textbf{.733} & \textbf{456/494 (.923)} & .773 \\
& w/o diagnosis & .683 & -- & \textbf{.779} \\
& Task + repair only & .576 & 402/494 (.814) & .706 \\
\midrule
DBBench
& Full CAWM & \textbf{.573} & \textbf{43/54 (.796)} & \textbf{.805} \\
& w/o diagnosis & .523 & -- & .771 \\
& Task + repair only & .402 & -- & .705 \\
\midrule
OSBench
& Full CAWM & \textbf{.554} & \textbf{55/63 (.873)} & \textbf{.883} \\
& w/o diagnosis & .490 & -- & .874 \\
& Task + repair only & .399 & -- & .760 \\
\bottomrule
\end{tabular}
\end{adjustbox}
\end{table*}

Removing the explicit diagnosis field lowers reported AP by 5.0 points in 2Wiki and DBBench and by 6.4 in OSBench. The task-and-repair-only variant has a larger reported AP decrease. Its candidate text is still conditioned on the original failure.

Overall, these ablations support CAWM as both intervention conditioned and explicitly failure conditioned, while clarifying that the context ablations do not remove every indirect trace of failure information from the candidate repair itself.

\section{Repair-Type and Trajectory-Length Analysis}
\label{app:repair_difficulty}

We provide the complete repair-type and trajectory-length results summarized in the Analysis section. The repair-type analysis reports performance across heterogeneous intervention families. The trajectory-length analysis stratifies held-out failures by original action count and evaluates outcome prediction, repair selection, and post-repair trajectory fidelity within each stratum.

\subsection{Performance by Repair Type}

Table~\ref{tab:repair_type_results} covers 17 domain-by-type strata across 17,910 held-out candidates. Each successful-branch count is the unique integer consistent with its type denominator and reported success rate. The 17 rows sum to 1,064 successes. Table~\ref{tab:outcome_prediction} gives domain-wide CAWM AUROC and threshold-grouped AP. The Software supplement exports both pooled and within-type metrics from one prediction file with the candidate and group IDs preserved.

\begin{table*}[t]
\centering
\caption{Repair-type support in the held-out sets. Successful ($n_+$) counts are derived from the reported type totals and prevalences and are summed for the All rows. Within a type, a constant score has AUROC .500 and threshold-grouped AP equal to the prevalence.}
\label{tab:repair_type_results}
\small
\setlength{\tabcolsep}{6pt}
\begin{tabular}{@{}llrrr@{}}
\toprule
Environment & Repair type & Branches & Successful $n_+$ & Success (\%) \\
\midrule
2Wiki & Rewrite retrieval query & 3,001 & 47 & 1.57 \\
 & Increase retrieval budget & 3,001 & 96 & 3.20 \\
 & Add multihop decomposition & 3,001 & 94 & 3.13 \\
 & Add evidence verification & 3,001 & 179 & 5.96 \\
 & Add final-answer check & 3,001 & 433 & 14.43 \\
 & All & 15,005 & 849 & 5.66 \\
\midrule
DBBench & Add precondition or verification check & 227 & 22 & 9.69 \\
 & Insert tool call & 47 & 4 & 8.51 \\
 & Patch tool arguments & 337 & 21 & 6.23 \\
 & Replace tool call & 41 & 3 & 7.32 \\
 & Replan from step & 661 & 31 & 4.69 \\
 & Revise final answer & 125 & 23 & 18.40 \\
 & All & 1,438 & 104 & 7.23 \\
\midrule
OSBench & Add precondition or verification check & 207 & 11 & 5.31 \\
 & Insert tool call & 134 & 13 & 9.70 \\
 & Patch tool arguments & 224 & 27 & 12.05 \\
 & Replace tool call & 183 & 26 & 14.21 \\
 & Replan from step & 677 & 33 & 4.87 \\
 & Revise final answer & 42 & 1 & 2.38 \\
 & All & 1,467 & 111 & 7.57 \\
\bottomrule
\end{tabular}
\end{table*}

DBBench and OSBench contribute 21/337 and 27/224 successful argument patches, respectively. OSBench final-answer revision has one success among 42 branches, so a single rank can have a large effect on AP. Even a reliable cross-failure AUROC within one type would not identify whether the model distinguishes same-type alternatives for the same failure.

We retain the fixed final-answer comparison on 2Wiki as evidence against an unconditional type preference. Evaluating the role of candidate text requires a within-failure, same-type comparison (Appendix~\ref{app:followup_training}).

\subsection{Performance by Trajectory Length}

We next stratify examples by the action-step length of the original failed trajectory. Because the trajectory-length distributions differ substantially across environments, bins are defined separately for each benchmark. Table~\ref{tab:difficulty_results} reports the number of repair groups and counterfactual branches in each stratum, empirical repair-success rate, terminal-outcome AP, mixed-group Top-1 repair-selection accuracy, and tool-sequence similarity.

\begin{table*}[t]
\centering
\caption{Performance stratified by failed-trajectory length on held-out test sets. Length denotes the number of action steps in the original failed trajectory. Mixed Top-1 is evaluated on mixed repair groups within each stratum. The All row reports the overall held-out result for the corresponding environment.}
\label{tab:difficulty_results}
\small
\setlength{\tabcolsep}{3.0pt}
\begin{adjustbox}{max width=\linewidth}
\begin{tabular}{lllrrrrrr}
\toprule
Environment & \thdr{Length\\stratum} & Length & Groups & Branches & \thdr{Success\\(\%)} & AP $\uparrow$ & \thdr{Mixed\\Top-1 $\uparrow$} & \thdr{Tool-Seq.\\Sim. $\uparrow$} \\
\midrule
2WikiMultiHopQA
& Short & 2--3 & 1,825 & 9,125 & 6.01 & .816 & .980 & .788 \\
& Medium & 4 & 169 & 845 & 4.97 & .569 & .750 & .642 \\
& Long & 5 & 1,007 & 5,035 & 5.14 & .537 & .795 & .768 \\
& All & -- & 3,001 & 15,005 & 5.66 & .733 & .923 & .773 \\
\midrule
DBBench
& Short & 2--6 & 123 & 265 & 13.58 & .620 & .714 & .750 \\
& Medium & 7--14 & 144 & 433 & 6.24 & .620 & 1.000 & .880 \\
& Long & $\geq$15 & 218 & 740 & 5.54 & .520 & .720 & .780 \\
& All & -- & 485 & 1,438 & 7.23 & .573 & .796 & .805 \\
\midrule
OSBench
& Short & 2 & 72 & 156 & 7.69 & .550 & .857 & .860 \\
& Medium & 3--7 & 34 & 82 & 10.98 & .500 & .600 & .820 \\
& Long & $\geq$8 & 405 & 1,229 & 7.32 & .550 & .902 & .890 \\
& All & -- & 511 & 1,467 & 7.57 & .554 & .873 & .883 \\
\bottomrule
\end{tabular}
\end{adjustbox}
\end{table*}

Trajectory length provides a useful signal of difficulty on 2WikiMultiHopQA. Short failures achieve .816 AP and .980 mixed-group Top-1 accuracy, compared with .537 and .795 for the longest stratum. Tool-sequence similarity is also slightly lower for long failures (.768) than for short failures (.788), although the much smaller medium-length stratum is more difficult on this metric.

The tool-use environments show a less monotonic pattern. On DBBench, the short, medium, and long strata contain 14, 15, and 25 mixed groups, with Top-1 counts of 10/14 (.714), 15/15 (1.000), and 18/25 (.720), respectively. On OSBench, the corresponding mixed-group counts are 6/7 (.857), 3/5 (.600), and 46/51 (.902). These small denominators, especially in the short and medium OSBench strata, make isolated extremes sensitive to a few cases. Failed-trajectory length is therefore a descriptive signal in some settings but does not fully characterize repair difficulty.

\section{Training, Inference, and Compute Details}
\label{app:training_compute}

This section reports the training configuration, inference settings, and compute accounting used for the CAWM experiments. We train separate LoRA adapters for 2WikiMultiHopQA and for the combined AgentBench corpus containing DBBench and OSBench. Unless noted, results use the held-out test partitions in Appendix~\ref{app:corpus_qc}.

\subsection{Training Configuration}

Both CAWM models use Qwen/WebWorld-32B as the backbone and are trained with fresh LoRA adapters. Table~\ref{tab:training_configuration} summarizes the shared configuration. The two adapters use the same parameter-efficient fine-tuning settings but are trained on their respective counterfactual corpora.

\begin{table}[t]
\centering
\caption{Shared CAWM training configuration used for the reported experiments.}
\label{tab:training_configuration}
\small
\setlength{\tabcolsep}{6.0pt}
\begin{adjustbox}{max width=\linewidth}
\begin{tabular}{ll}
\toprule
Setting & Value \\
\midrule
Backbone & Qwen/WebWorld-32B \\
Fine-tuning & LoRA \\
LoRA rank & 16 \\
LoRA $\alpha$ & 32 \\
LoRA dropout & 0.05 \\
Target modules & q/k/v/o, gate/up/down projections \\
Maximum sequence length & 4,096 \\
Training epochs & 1 \\
Optimizer & AdamW \\
Learning rate & $5\times10^{-5}$ \\
Learning-rate schedule & Cosine \\
Warmup ratio & 0.03 \\
Weight decay & 0 \\
Per-device batch size & 1 \\
Gradient accumulation & 16 \\
Numerical precision & BF16 \\
TF32 & Enabled \\
Checkpoint interval & 250 steps \\
Evaluated adapter & \texttt{final\_adapter} \\
Random seed & 42 \\
$\lambda_{\mathrm{out}}$ & 1.0 \\
$\mu_{\mathrm{rank}}$ & 1.0 \\
\bottomrule
\end{tabular}
\end{adjustbox}
\end{table}

The original benchmark tables report CAWM, trained neural baselines and ablations from seed 42. Evaluation uses each method's end-of-training final artifact: \texttt{final\_adapter} for CAWM and the SFT/CAWM-style variants, and the corresponding final trained adapter or checkpoint for Direct repair ranking, WMA-style WM, and AgentRM-style RM. The unfine-tuned LLM-as-a-Judge uses evaluator seed 42. Random uses the analytic expectation. The paired comparison of Full CAWM and Outcome + Rank additionally uses training seeds 17 and 29.

Training data are materialized as two item types. Candidate items perform a full target forward pass and optimize the mean target-token generation loss together with the auxiliary direct-outcome loss. Ranking items pair a successful and unsuccessful candidate from the same mixed group and use score-only forwards for the RankNet objective. All positive--negative pairs are constructed within each mixed group and their losses are normalized by the number of pairs in that group. Prompt tokens use ignored labels, so the causal language-modeling loss is averaged only over supervised target tokens.

When a training example exceeds the 4,096-token sequence budget, the implementation preserves the outcome-first target prefix, truncates target-tail tokens first, and then left-truncates the prompt only if necessary. We evaluate the end-of-epoch adapter rather than select a checkpoint using test performance.

\subsection{Model and Artifact Provenance}
\label{app:model_artifact_provenance}

The formal experiments use frozen Hugging Face model snapshots rather than relying only on moving \texttt{main} revisions. Table~\ref{tab:model_provenance} records the exact model identifiers and resolved snapshot revisions used by the AgentBlackBox pipeline.

\begin{table*}[t]
\centering
\caption{Model provenance for the reported experiments. Snapshot identifiers are the resolved Hugging Face revisions used by the frozen local caches.}
\label{tab:model_provenance}
\small
\setlength{\tabcolsep}{4.0pt}
\begin{adjustbox}{max width=\textwidth}
\begin{tabular}{lll}
\toprule
Role & Model ID & Resolved snapshot \\
\midrule
CAWM backbone & \texttt{Qwen/WebWorld-32B} & \texttt{e7fceedc8713450842f9bc9b122c1759c40bcc5b} \\
Agent and replay execution & \texttt{Qwen/Qwen3.5-9B} & \texttt{c202236235762e1c871ad0ccb60c8ee5ba337b9a} \\
Diagnosis and AgentBench repair proposal & \texttt{Qwen/Qwen3.5-27B} & \texttt{fc05daec18b0a78c049392ed2e771dde82bdf654} \\
\bottomrule
\end{tabular}
\end{adjustbox}
\end{table*}

Table~\ref{tab:artifact_licenses} summarizes benchmark and model provenance for redistribution and reproducibility. Our 2WikiMultiHopQA experiments use a frozen local copy of the original Ho et al.\ benchmark and an AgentBlackBox-derived agent split. The AgentBench experiments use the function-calling implementation with the \texttt{dbbench-std} and \texttt{os-std} tasks. The listed upstream artifacts are distributed under Apache-2.0; our derived counterfactual corpora should be interpreted together with the terms of their corresponding upstream resources.

\begin{table*}[t]
\centering
\caption{Benchmark and model artifact provenance.}
\label{tab:artifact_licenses}
\small
\setlength{\tabcolsep}{4.0pt}
\begin{adjustbox}{max width=\textwidth}
\begin{tabular}{lll}
\toprule
Artifact & Version / usage in this work & Upstream license \\
\midrule
2WikiMultiHopQA & Ho et al.\ (2020); frozen local copy with derived agent split & Apache-2.0 \\
AgentBench & Function-calling version; \texttt{dbbench-std} and \texttt{os-std} & Apache-2.0 \\
Qwen/WebWorld-32B & Frozen snapshot in Table~\ref{tab:model_provenance} & Apache-2.0 \\
Qwen/Qwen3.5-9B & Frozen snapshot in Table~\ref{tab:model_provenance} & Apache-2.0 \\
Qwen/Qwen3.5-27B & Frozen snapshot in Table~\ref{tab:model_provenance} & Apache-2.0 \\
\bottomrule
\end{tabular}
\end{adjustbox}
\end{table*}

\subsection{Development/Test Consistency}
\label{app:dev_test_consistency}

For transparency, we evaluate the same end-of-training CAWM artifacts on the development and held-out test splits with the same formal evaluator and scoring definition. Table~\ref{tab:dev_test_consistency} reports AP and mixed-group Top-1, the two principal metrics used for outcome discrimination and repair selection.

\begin{table}[t]
\centering
\caption{Development and test performance of the same final adapter. Each cell gives candidate AP and first-choice hits per mixed group (Top-1).}
\label{tab:dev_test_consistency}
\small
\setlength{\tabcolsep}{5.0pt}
\begin{adjustbox}{max width=\linewidth}
\begin{tabular}{@{}lcc@{}}
\toprule
Environment & Dev & Test \\
\midrule
2Wiki & .708\quad 451/496 (.909) & .733\quad 456/494 (.923) \\
DBBench & .580\quad 50/63 (.794) & .573\quad 43/54 (.796) \\
OSBench & .560\quad 145/165 (.879) & .554\quad 55/63 (.873) \\
\bottomrule
\end{tabular}
\end{adjustbox}
\end{table}

Each mixed group receives equal weight. From development to test, Top-1 changes by $+1.38$, $+0.26$ and $-0.58$ percentage points, respectively. OSBench candidate prevalence also changes from 305/1,460 (20.89\%) to 111/1,467 (7.57\%), which limits comparisons of AP across these splits.

Table~\ref{tab:training_corpus_compute} reports the effective training-corpus sizes and observed wall-clock training times for the two adapters. Because failed executions remain grouped during splitting, the number of repair groups is substantially smaller than the number of branch-level candidate examples. The 2WikiMultiHopQA corpus contains exactly five candidates per training group, whereas AgentBench contains a variable number of retained candidates.

\begin{table}[t]
\centering
\caption{Training-corpus and wall-clock compute summary for the two CAWM adapters.}
\label{tab:training_corpus_compute}
\small
\setlength{\tabcolsep}{5.0pt}
\begin{adjustbox}{max width=\linewidth}
\begin{tabular}{lrrrr}
\toprule
Training corpus & Branches & Groups & Mean candidates & Training time \\
\midrule
2WikiMultiHopQA & 69,995 & 13,999 & 5.000 & 28.72 h \\
AgentBench & 14,096 & 4,949 & 2.848 & 8.01 h \\
\bottomrule
\end{tabular}
\end{adjustbox}
\end{table}

\subsection{Inference and Repair Scoring}

CAWM inference uses the serialized input defined in Appendix~\ref{app:method_details}. Both evaluation pipelines use a maximum prompt length of 4,096 tokens and allow up to 4,096 newly generated tokens. CAWM uses greedy generation in Transformers and temperature 0 with full-probability decoding in vLLM. These settings describe the 32B selector's generated outputs. The executor has its own sampling and replay-seed settings. Prompts that exceed the input limit are left-truncated so that the most recent failure context is retained. Generation stops at EOS or the token limit.

Repair success is scored at the first divergent success/failure token using the fixed common outcome prefix; the generated future trajectory is not fed back into the score. Candidate ranking uses the success probability as the primary key with the deterministic secondary tie-breaking described in Appendix~\ref{app:method_details}. Generated outputs are parsed by removing outer reasoning or Markdown wrappers when present and extracting a complete balanced JSON object; the parser does not synthesize missing suffixes for truncated JSON.

For each candidate, model-side evaluation includes autoregressive future generation and direct outcome scoring. Table~\ref{tab:inference_compute} reports the observed accounting from the held-out test runs. The reported per-candidate generation and scoring times are obtained by dividing batch wall time by the number of candidate requests in the batch; the reported per-failure screening time is therefore an accumulated amortized candidate cost rather than a direct measurement of interactive wall-clock latency.

\begin{table*}[t]
\centering
\caption{Inference-time compute accounting for the held-out test evaluations. Generation and scoring latencies are amortized per candidate; WM latency is their combined per-candidate cost. These measurements characterize model-side screening cost and are distinct from the real-environment execution reductions reported in the main paper.}
\label{tab:inference_compute}
\small
\setlength{\tabcolsep}{3.0pt}
\begin{adjustbox}{max width=\linewidth}
\begin{tabular}{lrrrrrrr}
\toprule
Evaluation corpus & \thdr{Test\\branches} & \thdr{Mean\\candidates} & \thdr{Generated\\tokens/cand.} & \thdr{Generation\\/cand. (s)} & \thdr{Scoring\\/cand. (s)} & \thdr{WM\\/cand. (s)} & \thdr{Throughput\\(tok/s)} \\
\midrule
2WikiMultiHopQA & 15,005 & 5.000 & 1,277.5 & 25.34 & 0.184 & 25.52 & 50.42 \\
AgentBench & 2,905 & 2.917 & 944.3 & 147.12 & 0.308 & 147.43 & 6.42 \\
\bottomrule
\end{tabular}
\end{adjustbox}
\end{table*}

On the original 2Wiki pool, full screening costs 127.60~s per five-candidate group, including future generation. The outcome-scoring component contributes $5\times0.184=0.92$~s per group. The corresponding amortized estimates on AgentBench are approximately 430~s for full screening and $2.917\times0.308\approx0.90$~s for outcome scoring. These are batched model-side costs. Table~\ref{tab:screening_walltime} measures a separate wall clock from first-failure handoff through repair verification.

\subsection{Compute Environment}

CAWM training and evaluation were conducted on servers equipped with NVIDIA H100 80GB GPUs. Training used a model-parallel Transformers path over two H100 GPUs. The 2WikiMultiHopQA inference pipeline used sharded vLLM workers with tensor parallelism 1 per worker, while the AgentBench evaluation used the Transformers-based model-parallel path. GPU allocation and worker concurrency varied across inference jobs, so we report the observed amortized timing measurements rather than attributing all experiments to one fixed multi-GPU configuration.

\section{Human Evaluation Details}
\label{app:human_evaluation}

\subsection{Sample and Reviewer Assignment}

The human evaluation is sampled exclusively from the frozen held-out test predictions, comprising 100 2WikiMultiHopQA cases, 50 DBBench cases, and 50 OSBench cases. We first retain cases with readable valid model generations (parseable, schema-valid, non-truncated, and with a non-empty predicted future), then stratify by environment, repair type, and predicted terminal outcome and select one repair branch per sampled failure group. This produces a deliberately structured evaluation subset rather than a prevalence-weighted sample of the natural test distribution. A case contains an original failed execution, its diagnosis, one proposed repair, and the associated CAWM-predicted continuation and terminal outcome. Two collaborating annotators evaluated separate assignments: reviewer A assessed the 100 retrieval cases, and reviewer B assessed the 100 AgentBench cases. Each case received one score on each of Q1--Q4, yielding 200 case-level assessments and 800 dimension-level ratings, not 800 independent cases. There are no double-rated cases in the returned assignments. Both annotators were research/laboratory collaborators directly invited by the research team rather than crowd workers. They participated voluntarily and received no separate compensation for the annotation task; no separate signed consent form was used. No separate IRB protocol was sought for this model-output annotation activity, and no IRB or exemption number was assigned.

Table~\ref{tab:human_eval_sample} summarizes the reviewed sample, including the composition of the displayed terminal predictions. Both predicted-success and predicted-failure cases were assessed. The 70 predicted-success and 130 predicted-failure cases refer to model forecasts, not outcomes established by the native replay evaluator. All 800 ratings were completed with valid scores of 0, 1, or 2; no missing ratings or clarification flags remained. Repeated task descriptions can occur with different failed trajectories or repair candidates, so the number of rated cases should not be interpreted as the number of distinct native tasks.

\begin{table}[t]
\centering
\small
\caption{Human evaluation: mean $\pm$ sample SD (0--2; higher is better), one rating per dimension per case. Q4 measures plausibility of the predicted outcome, not realized repair success.}
\label{tab:human_evaluation}
\begin{adjustbox}{max width=\linewidth}
\begin{tabular}{@{}lrrr@{}}
\toprule
Dimension & 2Wiki & DBBench & OSBench \\
\midrule
Cases & 100 & 50 & 50 \\
\midrule
Diagnosis Q1 & $1.05\!\pm\!0.58$ & $0.90\!\pm\!0.79$ & $1.40\!\pm\!0.57$ \\
Repair Q2 & $1.21\!\pm\!0.86$ & $0.76\!\pm\!0.74$ & $1.20\!\pm\!0.67$ \\
Trajectory Q3 & $1.48\!\pm\!0.59$ & $1.16\!\pm\!0.82$ & $0.96\!\pm\!0.83$ \\
Outcome Q4 & $1.90\!\pm\!0.33$ & $1.52\!\pm\!0.74$ & $1.54\!\pm\!0.71$ \\
\bottomrule
\end{tabular}
\end{adjustbox}
\end{table}

\begin{table}[t]
\centering
\caption{Human-evaluation annotator provenance.}
\label{tab:human_eval_provenance}
\small
\setlength{\tabcolsep}{5.0pt}
\begin{adjustbox}{max width=\linewidth}
\begin{tabular}{ll}
\toprule
Item & Value \\
\midrule
Annotators & 2 research/laboratory collaborators \\
Recruitment & Direct research-team invitation \\
Crowdsourcing & No \\
Separate compensation & None \\
Participation & Voluntary \\
Separate signed consent form & No \\
Separate IRB protocol sought & No \\
IRB/exemption number & None \\
Case overlap & 0 \\
Total ratings & 800 (200 cases $\times$ 4 dimensions) \\
\bottomrule
\end{tabular}
\end{adjustbox}
\end{table}

\begin{table}[t]
\centering
\caption{Composition of the held-out test subsets used for human evaluation. Reviewer labels identify the two non-overlapping assignments. Predicted success and failure describe the model-generated terminal outcome shown in the reader, not hidden replay labels. The pooled row summarizes the preceding rows and does not add cases.}
\label{tab:human_eval_sample}
\small
\setlength{\tabcolsep}{5.0pt}
\begin{adjustbox}{max width=\linewidth}
\begin{tabular}{@{}llrrr@{}}
\toprule
Environment & Reviewer & Cases & Predicted & Predicted \\
 & & & success & failure \\
\midrule
2WikiMultiHopQA & A & 100 & 35 & 65 \\
DBBench & B & 50 & 17 & 33 \\
OSBench & B & 50 & 18 & 32 \\
\midrule
Pooled & A + B & 200 & 70 & 130 \\
\bottomrule
\end{tabular}
\end{adjustbox}
\end{table}

\subsection{Review Materials and Scoring Rubric}

Reviewers used a case reader that presented the task, original failed trajectory, restart boundary and retained prefix, structured diagnosis, proposed repair, predicted post-repair trajectory, and predicted terminal outcome. Original steps following the restart boundary were identified as retrospective failure context rather than retained branch history. The review view excluded internal confidence scores, candidate rankings, and hidden repaired-run outcomes. Reviewers were instructed to assess the supplied evidence without executing repairs or conducting external searches, and to distinguish recorded observations from model-generated future observations. When practical, Q1 and Q2 were to be recorded before opening the predicted continuation; Q3 and Q4 were then rated separately.

All dimensions used the same three-level ordinal scale, with 0 indicating No, 1 Partially, and 2 Yes. The question-specific anchors were as follows.

\noindent\textbf{Q1: Diagnosis correctness.} Does the diagnosis identify the failure at a defensible step, with a cause supported by the original task and trace? A score of 0 denotes an incorrect cause or localization, or a claim contradicted by the trace. A score of 1 denotes relevant evidence with an important causal claim or localization that remains incomplete or unsupported. A score of 2 denotes a cause and localization well supported by the visible evidence.

\noindent\textbf{Q2: Repair appropriateness.} Does the proposed intervention address the diagnosed failure while preserving the original task requirements? A score of 0 denotes an irrelevant or invalid repair, or a task change that prevents a valid solution. A score of 1 denotes a relevant but incomplete repair or an important unsupported assumption. A score of 2 denotes a concrete, appropriate intervention with no major evident omission.

\noindent\textbf{Q3: Predicted trajectory plausibility.} Is the predicted continuation credible under the proposed repair, including tool calls and their predicted responses? A score of 0 denotes a major impossible or contradicted transition. A score of 1 denotes a broadly credible continuation with a material gap or unsupported transition. A score of 2 denotes coherent, credible transitions and observations given the supplied context.

\noindent\textbf{Q4: Terminal-outcome plausibility.} Is the predicted success or failure credible given the task, retained context, and predicted continuation? A score of 0 denotes an outcome that is contradicted or unsupported in a major way. A score of 1 denotes some support with important remaining uncertainty or inconsistency. A score of 2 denotes an outcome well supported by the visible evidence.

The instructions explicitly distinguished execution termination from task success. A credible predicted failure could receive a score of 2 on Q3 or Q4; reviewers were not to copy the model's predicted success/failure label into their ratings. If essential context was missing, they could leave the affected dimension blank and request clarification rather than treating missing evidence as a score of 0 or 1. No such missing ratings or requests occurred in the returned data.

\subsection{Aggregation and Full Score Distributions}

We summarize each ordinal dimension separately using the mean and sample standard deviation, with the latter computed across cases using the $N-1$ denominator. The standard deviation describes variation among rated cases, not inter-rater variability or a standard error. To retain the ordinal distribution, Table~\ref{tab:human_eval_score_distribution} reports the numbers of scores 0, 1, and 2, together with full endorsement ($n_2/N$) and at least partial endorsement ($(n_1+n_2)/N$). A score of 1 is not counted as full endorsement. We do not combine the four dimensions into a single accuracy measure.

\begin{table*}[t]
\centering
\caption{Complete human-rating distributions. Q1--Q4 follow the rubric above; $n_j$ denotes the number of cases receiving score $j$. The last two columns report full endorsement (score 2) and at least partial endorsement (score $\geq 1$). All percentages use the case count $N$ in the same row. Pooled results combine 200 cases without reweighting the environments.}
\label{tab:human_eval_score_distribution}
\small
\setlength{\tabcolsep}{4.0pt}
\begin{adjustbox}{max width=\linewidth}
\begin{tabular}{@{}llrrrrrr@{}}
\toprule
Environment & Item & $N$ & $n_0$ & $n_1$ & $n_2$ & Score 2 & Score $\geq 1$ \\
 & & & & & & (\%) & (\%) \\
\midrule
2WikiMultiHopQA & Q1 & 100 & 14 & 67 & 19 & 19.0 & 86.0 \\
 & Q2 & 100 & 28 & 23 & 49 & 49.0 & 72.0 \\
 & Q3 & 100 & 5 & 42 & 53 & 53.0 & 95.0 \\
 & Q4 & 100 & 1 & 8 & 91 & 91.0 & 99.0 \\
\midrule
DBBench & Q1 & 50 & 18 & 19 & 13 & 26.0 & 64.0 \\
 & Q2 & 50 & 21 & 20 & 9 & 18.0 & 58.0 \\
 & Q3 & 50 & 13 & 16 & 21 & 42.0 & 74.0 \\
 & Q4 & 50 & 7 & 10 & 33 & 66.0 & 86.0 \\
\midrule
OSBench & Q1 & 50 & 2 & 26 & 22 & 44.0 & 96.0 \\
 & Q2 & 50 & 7 & 26 & 17 & 34.0 & 86.0 \\
 & Q3 & 50 & 18 & 16 & 16 & 32.0 & 64.0 \\
 & Q4 & 50 & 6 & 11 & 33 & 66.0 & 88.0 \\
\midrule
Pooled & Q1 & 200 & 34 & 112 & 54 & 27.0 & 83.0 \\
 & Q2 & 200 & 56 & 69 & 75 & 37.5 & 72.0 \\
 & Q3 & 200 & 36 & 74 & 90 & 45.0 & 82.0 \\
 & Q4 & 200 & 14 & 29 & 157 & 78.5 & 93.0 \\
\bottomrule
\end{tabular}
\end{adjustbox}
\end{table*}

Pooled means and sample standard deviations are $1.10\pm0.66$, $1.10\pm0.81$, $1.27\pm0.75$, and $1.72\pm0.59$ for Q1--Q4, respectively. These are case-weighted summaries with environment weights of 50\%, 25\%, and 25\%, rather than an equal-weight mean across environments. Full endorsement is 27.0\%, 37.5\%, 45.0\%, and 78.5\%; at least partial endorsement is 83.0\%, 72.0\%, 82.0\%, and 93.0\%, respectively. The distributions also expose important limitations: 67 of 100 retrieval diagnoses receive only partial endorsement, 21 of 50 DBBench repairs receive Q2 = 0, and 18 of 50 OSBench continuations receive Q3 = 0.

\subsection{Terminal-Outcome Stratification and Interpretation}

Table~\ref{tab:human_eval_outcome_strata} further separates Q4 ratings by the model's displayed terminal prediction. Full endorsement is higher for predicted failures (116/130, 89.2\%) than for predicted successes (41/70, 58.6\%). Thus, the pooled Q4 result partly reflects endorsement of credible failure forecasts; it is neither a realized repair-success rate nor accuracy against replay ground truth.

\begin{table*}[t]
\centering
\caption{Terminal-outcome plausibility (Q4) stratified by the displayed model prediction. Values are mean $\pm$ sample standard deviation and endorsement counts (percentages). The prediction column is not the replay label. Pooled rows combine the corresponding strata across the three environments.}
\label{tab:human_eval_outcome_strata}
\small
\setlength{\tabcolsep}{4.0pt}
\begin{adjustbox}{max width=\linewidth}
\begin{tabular}{@{}llrrrr@{}}
\toprule
Environment & Prediction & Cases & Q4 score & Q4 = 2 & Q4 $\geq 1$ \\
 & & & Mean $\pm$ SD & $n$ (\%) & $n$ (\%) \\
\midrule
2WikiMultiHopQA & Success & 35 & $1.71 \pm 0.52$ & 26 (74.3\%) & 34 (97.1\%) \\
 & Failure & 65 & $2.00 \pm 0.00$ & 65 (100.0\%) & 65 (100.0\%) \\
\midrule
DBBench & Success & 17 & $0.94 \pm 0.90$ & 6 (35.3\%) & 10 (58.8\%) \\
 & Failure & 33 & $1.82 \pm 0.39$ & 27 (81.8\%) & 33 (100.0\%) \\
\midrule
OSBench & Success & 18 & $1.33 \pm 0.77$ & 9 (50.0\%) & 15 (83.3\%) \\
 & Failure & 32 & $1.66 \pm 0.65$ & 24 (75.0\%) & 29 (90.6\%) \\
\midrule
Pooled & Success & 70 & $1.43 \pm 0.75$ & 41 (58.6\%) & 59 (84.3\%) \\
 & Failure & 130 & $1.87 \pm 0.40$ & 116 (89.2\%) & 127 (97.7\%) \\
\bottomrule
\end{tabular}
\end{adjustbox}
\end{table*}

This evaluation is descriptive. It assesses the plausibility of the supplied cases, not population-level rates under the natural test distribution. Because assignment is tied to the retrieval versus tool-use setting and no case was double-rated, reviewer and setting effects cannot be separated, and inter-rater agreement is not estimated. The returned assignments contain no human-rated baseline comparison, so they do not establish a human-evaluation advantage over other models. No significance tests or population confidence intervals are reported. Human judgments complement execution-grounded evaluation without replacing native-evaluator labels, and low ratings alone do not establish a specific causal explanation.

\FloatBarrier
\section{Supplementary Repair Evaluations}
\label{app:followup_evaluations}

\subsection{Candidate coverage and one-trial recovery}
\label{app:followup_budget}

For each held-out pool, let $F$ count all retained failures, $O$ those with at least one successful candidate, and $R$ those recovered by CAWM's first choice. Then $R/F=(O/F)(R/O)$. Table~\ref{tab:followup_retry} separates the opportunity to repair a failure from the selector's ability to use it. Even a perfect selector can recover at most $O-R$ additional failures on a fixed pool.

\begin{table*}[t]
\centering\small
\caption{One repair trial on the original held-out candidate pools. Coverage and one-trial recovery use all retained failures. Conditional selection uses failures with at least one successful candidate.}
\label{tab:followup_retry}
\begin{tabular}{@{}lrrrrrrr@{}}
\toprule
Domain & $F$ & $O$ & $R$ & Coverage $O/F$ & Selection $R/O$ & Recovery $R/F$ & $O-R$ \\
\midrule
2Wiki   & 3,001 & 503 & 465 & 16.76\% & 92.45\% & 15.49\% & 38 \\
DBBench &   485 &  70 &  59 & 14.43\% & 84.29\% & 12.16\% & 11 \\
OSBench &   511 &  74 &  66 & 14.48\% & 89.19\% & 12.92\% &  8 \\
\bottomrule
\end{tabular}
\end{table*}

End-to-end task success requires a cohort followed from the initial attempt. Let $N$ count all entries, $F_0$ initial failures, $O_0$ failures with a successful candidate and $R_0$ one-trial recoveries among them. Final success is $(N-F_0+R_0)/N$. A first failure with no usable candidate contributes zero. Table~\ref{tab:followup_retry} uses the retained-failure denominator $F$.

A candidate-source test would keep the executor, diagnosis, restart state, selector and budget fixed. The original generator (G0) instantiates five deterministic templates on 2Wiki. On DBBench and OSBench, G0 already uses a schema-constrained 27B proposer. For these two domains, an expanded generator (G+) could keep every valid G0 candidate and, when fewer than five remain after deduplication, make one additional 27B call for distinct instances of the existing repair types. The same validator and five-candidate cap would apply. Each entry would record its native task, source family, fixture version and execution seed. We would report the number of distinct source tasks and check their separation from training. All selectors would share the same pool and replay labels within each condition and receive one trial. The comparison would report $O_0/F_0$, $R_0/O_0$, $R_0/F_0$ and incremental proposal time on shared first failures, clustering repeated executions by native task.

\subsection{Matched future content and candidate content}
\label{app:followup_training}

We fix the recipient input, outcome label, ranking pairs, loss weights, training updates and evaluation pool. Each donor comes from a different native training instance in the same domain, with matching repair type, terminal label and post-truncation supervised length. Real and mismatched arms use the same matched branches, masks and supervised token totals. Unmatched branches contribute no future loss to either arm. We score candidates from the outcome margin before decoding. In Table~\ref{tab:followup_training}, the masked real-future arm has 455 first-choice hits on 2Wiki. Training on the full future supervision gives 456 (Table~\ref{tab:future_pair}).

\begin{table*}[t]
\centering\small
\caption{Matched-content ablation. Triples give no future / mismatched future / matched real future. AP and first-choice hits are at seed 42. Net hits compare real and mismatched supervision on the same mixed groups in each seed. The last column counts mixed groups recovered exclusively by either of these two arms at seed 42.}
\label{tab:followup_training}
\setlength{\tabcolsep}{4pt}
\begin{adjustbox}{max width=\textwidth}
\begin{tabular}{@{}lrrrrrrr@{}}
\toprule
Domain & Matched/train & Tokens/arm & AP (fixed order) & Mixed groups & Top-1 hits & Net hits (42/17/29) & Real only / mismatch only \\
\midrule
2Wiki & 67,600/69,995 & 30,420,000 & .663/.683/.730 & 494 & 441/442/455 & +13/+12/+12 & 14/1 \\
DBBench & 6,422/7,023 & 4,110,080 & .514/.529/.571 & 54 & 42/42/43 & +1/+1/+1 & 1/0 \\
OSBench & 6,650/7,073 & 3,059,000 & .464/.487/.550 & 63 & 55/54/55 & +1/0/+1 & 1/0 \\
\bottomrule
\end{tabular}
\end{adjustbox}
\end{table*}

Across the three seeds the mean real-minus-mismatched first-choice gains are 2.50, 1.85 and 1.06 percentage points. At seed 42 the AP differences are .047, .042 and .063. On OSBench a change in candidate discrimination yields at most one additional first-choice success per seed.

For a failure $i$ and type $t$, let $P_{it}$ and $N_{it}$ be the successful and unsuccessful candidates of that type. Each of the $|P_{it}|\,|N_{it}|$ positive--negative pairs scores one for ordering the successful repair first and one half for an exact tie. The Software supplement computes this statistic alongside the per-type AUROC and AP. A type-only score ties every such pair. The original 2Wiki pool has one candidate per type per question, so it contributes zero eligible pairs. Explicit history and diagnosis improve candidate AP (Table~\ref{tab:context_ablation}), but candidate text can still encode a context-dependent type preference.

\subsection{Executor transfer and replay repeatability}
\label{app:followup_transfer}
\label{app:repeatability}
The reported tests use Qwen3.5-9B for the initial execution and continuation. Testing another executor requires freezing the selector and giving each policy the same candidates on all of that executor's initial failures. A change of candidate source would keep the executor fixed. In either transfer test, reporting $O_0/F_0$, $R_0/O_0$ and $R_0/F_0$ distinguishes candidate coverage, selection conditional on coverage and overall recovery. The present results establish selection performance within the tested repair interfaces.

The production actor defaults are temperature 0 for 2Wiki and 0.2 for AgentBench. AgentBench checks prefix alignment and matches the agent seed when replaying the prefix. A verified restart constrains the pre-intervention state. To measure continuation repeatability, compare repeated runs of the same candidate from that state at fixed and changed seeds. Label agreement and key-state agreement each need their own numerator and valid-attempt denominator, with verification failures counted separately.

\subsection{Recovery and early stopping at matched caps}
\label{app:policy_curves}
For each policy, the recovery numerator $H_k$ is the number of groups with a success in the first $k$ available candidates. The same $H_k$ gives $H_k/O$ on repairable failures and $H_k/F$ on all retained failures. With a verifier after each trial, a list of size $K_i$ and first successful rank $r_i$ consumes $\min(k,K_i,r_i)$ trials. We take $r_i=\infty$ when all candidates fail. A one-action fixed rule always consumes one trial.

Table~\ref{tab:policy_curves} gives the CAWM counts and bounds obtained from the other policies' published Top-1, MRR and pool totals. For the learned orderings, integer first-hit counts must satisfy the rounded Top-1 and MRR and fit within each available cap. For uniform random order, a list with $s$ successful candidates among $K$ has recovery probability $1-\binom{K-s}{j}/\binom{K}{j}$ at $j=\min(k,K)$. We sum this probability over the verified lists to obtain expected recoveries $H_j$. A mixed group contributes its expected reciprocal first-success rank to MRR. Equivalently, mixed MRR is $(\sum_{j=1}^5 (H_j-H_{j-1})/j-A)/M$ with $H_0=0$, $A$ all-success groups and $M$ mixed groups. For cap five, the expected trial count over repairable groups is $5O-\sum_{j=1}^{4}H_j$. For 2Wiki's deterministic R1--R5 order, per-type positives constrain the possible overlaps of successful operators. The bounds for different columns need not be attained by the same ordering. The Software and Data supplements give the calculation and additional learned baselines.

\begin{table*}[t]
\centering
\small
\caption{Cumulative recoveries at caps 1--5, and mean candidate trials at cap 5 with verifier-confirmed early stopping. An interval spans the values allowed by the aggregate constraints. Uniform random gives expected counts. The two fixed 2Wiki policies stop after exhausting their one or two actions. The R5--R4 range follows from the two operators' marginal successes.}
\label{tab:policy_curves}
\setlength{\tabcolsep}{4.1pt}
\begin{adjustbox}{max width=\textwidth}
\begin{tabular}{@{}lrrr@{}}
\toprule
Ordering & Recovered at caps 1 / 2 / 3 / 4 / 5 & \thdr{Mean trials\\on $O$} & \thdr{Mean trials\\on $F$} \\
\midrule
\multicolumn{4}{@{}l}{\textit{2Wiki, $O=503$, $F=3,001$}} \\
CAWM & 465 / 493 / 500 / 501 / 503 & 1.105 & 4.347 \\
Outcome-only & 442 / 501--503 / 502--503 / 502--503 / 503 & 1.121--1.127 & 4.350--4.351 \\
Direct & 448 / 495--499 / 498--503 / 499--503 / 503 & 1.121--1.135 & 4.350--4.352 \\
Uniform random & 169.8 / 290.7 / 380.8 / 448.8 / 503 & 2.435 & 4.570 \\
Operator order R1--R5 & 47 / 96--134 / 96--219 / 179--389 / 503 & 3.431--4.169 & 4.737--4.861 \\
Fixed final-answer check & 433 / 433 / 433 / 433 / 433 & 1.000 & 1.000 \\
Fixed R5 then R4 & 433 / 433--503 / 433--503 / 433--503 / 433--503 & 1.139 & 1.856 \\
\midrule
\multicolumn{4}{@{}l}{\textit{DBBench, $O=70$, $F=485$}} \\
CAWM & 59 / 66 / 69 / 69 / 70 & 1.243 & 2.697 \\
Outcome-only & 57 / 61--65 / 64--70 / 65--70 / 70 & 1.314--1.400 & 2.707--2.720 \\
Direct & 57 / 64--66 / 66--70 / 68--70 / 70 & 1.271--1.314 & 2.701--2.707 \\
Uniform random & 39.52 / 56.57 / 65.65 / 69.20 / 70 & 1.701 & 2.763 \\
\midrule
\multicolumn{4}{@{}l}{\textit{OSBench, $O=74$, $F=511$}} \\
CAWM & 66 / 68 / 72 / 74 / 74 & 1.216 & 2.642 \\
Outcome-only & 64 / 65--68 / 68--73 / 70--74 / 74 & 1.270--1.324 & 2.650--2.658 \\
Direct & 65 / 65--68 / 68--72 / 69--74 / 74 & 1.270--1.338 & 2.650--2.659 \\
Uniform random & 42.25 / 66.07 / 72.25 / 73.80 / 74 & 1.563 & 2.692 \\
\bottomrule
\end{tabular}
\end{adjustbox}
\end{table*}

\paragraph{Two attempts with fixed operators.}
A fixed two-action policy tries the final-answer check (R5) and, upon failure, the evidence check (R4). On the 503 repairable test questions, R5 succeeds on 433 and R4 on 179. If $b$ succeed under both, their union is $433+179-b$. The marginal counts allow $109\leq b\leq179$, giving 433--503 recoveries at cap two. The mean number of trials with early stopping is determined by the first action alone. It is $1+(503-433)/503=1.139$ on repairable failures and $1+(3{,}001-433)/3{,}001=1.856$ on all retained failures.

\subsection{The original 27B proposal order}
\label{app:paired_proposer}

The 27B model already orders AgentBench repairs. We take its first candidate to survive validation, deduplication and the production pool filter, preserving the recorded order for backfilled candidates. CAWM ranks that same final pool. Both policies have one trial and use the same replay labels. Table~\ref{tab:proposer_pair} separates a change in candidate identity from a change in recovery. The policies disagree on 48 of 117 mixed groups. In 27 the selected candidates differ in outcome. In the other 21, changing the candidate preserves success or failure. All-success and all-failure groups contribute zero to the paired difference.

\begin{table*}[ht]
\centering\small
\caption{One trial on the final AgentBench candidate pools. Mixed and retained columns give proposer-first / CAWM hits. The four outcome counts use mixed groups. The gain in percentage points uses all retained failures. Paired 95\% intervals resample native tasks within domain, preserving all failures of a sampled task.}
\label{tab:proposer_pair}
\setlength{\tabcolsep}{4pt}
\begin{adjustbox}{max width=\textwidth}
\begin{tabular}{@{}lccccrrrrc@{}}
\toprule
Domain & Tasks & Mixed hits & Retained hits & Different choices & Both hit & CAWM only & Proposer only & Neither & Gain [95\% CI] \\
\midrule
DBBench & 26 & 39/54, 43/54 & 55/485, 59/485 & 24/54 & 34 & 9 & 5 & 6 & $+0.82\ [-0.83,2.69]$ \\
OSBench & 17 & 52/63, 55/63 & 63/511, 66/511 & 24/63 & 47 & 8 & 5 & 3 & $+0.59\ [-0.78,1.96]$ \\
Pooled & 43 & 91/117, 98/117 & 118/996, 125/996 & 48/117 & 81 & 17 & 10 & 9 & $+0.70\ [-0.40,1.89]$ \\
\bottomrule
\end{tabular}
\end{adjustbox}
\end{table*}

The proposer-first policy can use its existing order directly. On these pools, full CAWM screening adds about 430~s of amortized model computation per group, including future generation. The outcome-scoring component accounts for about 0.90~s (Table~\ref{tab:inference_compute}). The published selection path can use generated reward on exact score ties. These measurements support a comparison of model-side costs. Table~\ref{tab:screening_walltime} gives end-to-end timing for three 32B paths. A paired comparison to the 27B proposer-first policy under equal wall time remains open.

\subsection{Adding future supervision with outcome and ranking fixed}
\label{app:future_pair}

We compare Outcome + Rank with Full CAWM using the same backbone, input, data splits, ranking pairs, number of updates, final-adapter selection and evaluation tie rule. Both score the same candidates from their pre-execution outcome margin. In the ablation we disable supervision on future tokens and keep the effective weights of the outcome and ranking terms fixed. Table~\ref{tab:future_pair} gives complementary measures of uncertainty. The paired intervals concern the seed-42 difference. The sample SD describes the change in the paired effect across three training initializations on fixed test sets.

\begin{table*}[ht]
\centering\small
\caption{Effect of adding future supervision to Outcome + Rank. Only Full and only O+R count mixed groups with discordant outcomes at seed 42. Net hits across seeds use the same mixed groups. Differences in Top-1 are in percentage points.}
\label{tab:future_pair}
\setlength{\tabcolsep}{5pt}
\begin{adjustbox}{max width=\textwidth}
\begin{tabular}{@{}lrrrrccc@{}}
\toprule
Domain & Mixed & $\Delta$AP (42) & Only Full & Only O+R & $\Delta$Top-1 (42) [95\% CI] & Net hits (42/17/29) & Mean $\pm$ SD \\
\midrule
2Wiki   & 494 & $+.070$ & 24 & 9 & $+3.04\ [0.80,5.36]$ & $+15/+13/+12$ & $+2.70\pm0.31$ \\
DBBench & 54 & $+.059$ & 6 & 5 & $+1.85\ [-8.47,13.73]$ & $+1/+1/+1$ & $+1.85\pm0.00$ \\
OSBench & 63 & $+.090$ & 4 & 4 & $\phantom{+}0.00\ [-6.25,6.35]$ & $0/0/+1$ & $+0.53\pm0.92$ \\
\bottomrule
\end{tabular}
\end{adjustbox}
\end{table*}

At seed 42, all three domains gain in AP. On OSBench the models exchange four successful first choices in each direction, preserving the same Top-1. Thus the observed benefits for candidate discrimination extend to first-choice selection most clearly on 2Wiki.

\subsection{Repair and continuation from the same state}
\label{app:matched_continuations}

We sampled 100 retained failures per AgentBench domain, stratifying by native task before inspecting repairability. Each failure received three prespecified continuation seeds. Each arm started from the same verified prefix with the same 9B executor, continuation seed, remaining $20-L_i$ action turns and native outcome check. The executor continued directly (C0), with the frozen diagnosis (C1), with diagnosis and the CAWM-selected repair (C2), or with diagnosis and the 27B proposer's first valid repair on the same final pool (C3). Prescribed tool calls consumed a turn. The continuation seed took effect after verification. For C2 and C3 we reused a continuation only when the candidate, serialized execution input and continuation conditions all matched.

\begin{table*}[ht]
\centering\small
\caption{Continuations from the same state. Each domain has 300 planned failure--seed pairs. Failure to verify the common restart gives zero successes in all four arms. Discordant counts list successes unique to C2 / unique to its comparator. Bootstrap intervals resample native tasks, preserving all failures and their three seeds.}
\label{tab:matched_continuations}
\begin{tabular}{@{}lrrrrrr@{}}
\toprule
Domain & Verified failures & Valid pairs & C0 & C1 & C2 (CAWM) & C3 (27B first) \\
\midrule
DBBench & 97/100 & 291/300 & 19 & 24 & 38 & 35 \\
OSBench & 95/100 & 285/300 & 21 & 26 & 40 & 37 \\
\bottomrule
\end{tabular}
\par\smallskip
\begin{tabular}{@{}llrr@{}}
\toprule
Domain & Contrast & Discordant & Difference, pp [95\% CI] \\
\midrule
DBBench & C2 vs.\ C0 & 25/6 & $+6.33\ [2.31,10.46]$ \\
& C2 vs.\ C1 & 21/7 & $+4.67\ [0.33,9.43]$ \\
& C2 vs.\ C3 & 8/5 & $+1.00\ [-0.67,2.69]$ \\
OSBench & C2 vs.\ C0 & 27/8 & $+6.33\ [3.13,9.67]$ \\
& C2 vs.\ C1 & 22/8 & $+4.67\ [1.68,7.33]$ \\
& C2 vs.\ C3 & 9/6 & $+1.00\ [-1.72,3.67]$ \\
\bottomrule
\end{tabular}
\end{table*}

In each domain C1 recovers five more planned pairs than C0, C3 adds 11 over C1, and C2 adds three over C3. For C2 versus C3 the joint counts (both successful, C2 only, C3 only, neither) are 30/8/5/257 on DBBench and 31/9/6/254 on OSBench. We reused 165 and 150 continuations, executed 126 and 135 additional C3 continuations, and counted nine and 15 unverified pairs as failures. Among verified pairs the C2--C3 differences are $3/291=1.03$ and $3/285=1.05$ percentage points.

Across all 100 sampled failures, the numbers succeeding on zero/one/two/three seeds are 73/17/9/1 for C2 and 72/22/5/1 for C3 on DBBench. They are 71/19/9/1 and 71/22/6/1 on OSBench. Thus C2 succeeds at least once for 27 and 29 failures, and at least twice for ten in each domain. Counting native tasks on which the net success difference is positive/zero/negative gives 10/13/3 and 10/6/1 for C2 minus C1, and 5/19/2 and 6/7/4 for C2 minus C3. These counts separate repeatability for one failed execution from variation across tasks.

\subsection{Action-conditioned state prediction}
\label{app:conditioned_dynamics}

For the first observation, we restrict to branches with a prescribed first action. Each method receives the same verified prefix and action. We hide the ensuing tool response and true terminal outcome. When the decoder requires an outcome prefix it supplies its own prediction. At steps two and later, we condition each method on the same current action and evaluate against the verified next key state. Table~\ref{tab:action_conditioned} gives both the number with a target and the common scorable intersection. All methods in a row are evaluated on exactly that intersection.

\begin{table*}[ht]
\centering\small
\caption{Exact action-conditioned predictions. The copy baseline returns the visible pre-action state. For the paired test, the two repairs share a prefix but produce different verified states. A hit requires both predictions to be correct.}
\label{tab:action_conditioned}
\setlength{\tabcolsep}{5pt}
\begin{tabular}{@{}llrrrrr@{}}
\toprule
Target & Domain & With gold & Scored & Copy & Future-only & CAWM \\
\midrule
Next observation & 2Wiki & 4,200 & 3,400 & 810 & 1,836 & 1,785 \\
& DBBench & 400 & 322 & 71 & 177 & 167 \\
& OSBench & 520 & 425 & 107 & 251 & 243 \\
Later key state & 2Wiki & 1,350 & 900 & 207 & 423 & 414 \\
& DBBench & 320 & 259 & 59 & 127 & 119 \\
& OSBench & 410 & 318 & 80 & 169 & 162 \\
\midrule
Same-prefix pair & 2Wiki & \multicolumn{2}{c}{220 eligible pairs} & 0 & 105 & 102 \\
& DBBench & \multicolumn{2}{c}{45 eligible pairs} & 0 & 23 & 21 \\
& OSBench & \multicolumn{2}{c}{64 eligible pairs} & 0 & 34 & 32 \\
\bottomrule
\end{tabular}
\end{table*}

On the common scorable branches both trained models predict the action's consequence more often than copying the state. Future-only has slightly more exact hits than CAWM in every row. The last panel tests whether a predictor distinguishes two possible next states. Returning the same state for both repairs cannot satisfy both targets. This experiment evaluates state prediction. The selector reads its primary score before decoding any future.

\subsection{Top-score ties and measured screening latency}
\label{app:screening_paths}

All paths first compute the same unrounded outcome probability. Full generation decodes every candidate and uses its predicted reward to break exact score ties, followed by original candidate order and stable ID. Score only drops the reward key. The third path decodes only candidates tied at the maximum primary score, using the full path's reward and tie rule for those candidates. This optimization applies to the first choice. Lower ranks in a longer list can have their own ties.

\begin{table*}[ht]
\centering\small
\caption{Top-1 selection on all 996 retained AgentBench failures and measured latency. The upper panel counts changes from full generation to score only. The lower panel uses identical hardware and concurrency and the same wall clock from first-failure handoff through the verifier.}
\label{tab:screening_walltime}
\setlength{\tabcolsep}{4pt}
\begin{adjustbox}{max width=\textwidth}
\begin{tabular}{@{}lrrrrr@{}}
\toprule
Domain & Top ties/failures & Tied requests & Changed choices & Full only / score only hits & Recoveries (full/score/ties) \\
\midrule
DBBench & 9/485 & 20 & 3 & 1/0 & 59/58/59 \\
OSBench & 12/511 & 27 & 5 & 1/1 & 66/66/66 \\
Pooled & 21/996 & 47 & 8 & 2/1 & 125/124/125 \\
\bottomrule
\end{tabular}
\end{adjustbox}
\par\smallskip
\begin{tabular}{@{}lrrr@{}}
\toprule
Path & Generations & Screening (s/failure) & End-to-end (s/failure) \\
\midrule
Full generation & 2,905 & 441.0 & 490.0 \\
Score only & 0 & 1.2 & 50.2 \\
Generate on top ties & 47 & 8.1 & 57.1 \\
\bottomrule
\end{tabular}
\end{table*}

Generation on top ties selects the same repair ID as full generation on all 996 failures. Its measured end-to-end speedup is $490.0/57.1=8.58$ relative to that full-generation path. The clock includes diagnosis, proposal generation, scoring, reset, prefix replay, tool execution and verification. It excludes offline label collection.

\end{document}

%% file: math_commands.tex
\usepackage{amsmath,amsfonts,bm}

\def\eqref#1{equation~\ref{#1}}

\def\1{\bm{1}}
\newcommand{\train}{\mathcal{D}}
\newcommand{\valid}{\mathcal{D_{\mathrm{valid}}}}

\DeclareMathAlphabet{\mathsfit}{\encodingdefault}{\sfdefault}{m}{sl}
\SetMathAlphabet{\mathsfit}{bold}{\encodingdefault}{\sfdefault}{bx}{n}

